\documentclass[journal,compsoc,twoside,lettersize]{IEEEtran}

\ifCLASSOPTIONcompsoc
  \usepackage[nocompress]{cite}
\else
  \usepackage{cite}
\fi

\usepackage{graphicx}
\usepackage{amsmath}
\usepackage{mathrsfs}
\usepackage{array}
\usepackage{diagbox,xspace}

\makeatletter

\newcommand{\Rmnum}[1]{\expandafter\@slowromancap\romannumeral #1@}
\makeatother

\usepackage[ruled,vlined,linesnumbered]{algorithm2e}
\SetKwInOut{Input}{Input}\SetKwInOut{Output}{Output}
\SetAlCapSkip{0.4em}\DontPrintSemicolon
\SetKwComment{tcp}{$\triangleright$\ }{}\SetCommentSty{textit}
\usepackage{booktabs}
\usepackage{tikz}
\usepackage{makecell}
\usepackage{amssymb}
\usepackage{bm}
\usepackage[table]{xcolor}
\usepackage{threeparttable}
\usepackage{colortbl}
\usepackage{tabularx}
\usepackage{multirow}
\usepackage{hhline}
\usepackage{dsfont}
\usepackage{enumitem}
\usepackage{eucal}
\usepackage[american]{babel}
\usepackage{ragged2e}

\newcolumntype{L}[1]{>{\raggedright\arraybackslash}p{#1}}
\newcolumntype{C}[1]{>{\centering\arraybackslash}p{#1}}
\newcolumntype{R}[1]{>{\raggedleft\arraybackslash}p{#1}}

\usepackage{amsthm}

\newtheorem{proposition}{Proposition}

\usepackage[caption=false,font=footnotesize,labelfont=rm,textfont=rm]{subfig}
\usepackage{textcomp}
\usepackage{stfloats}
\usepackage{url}
\usepackage{verbatim}
\usepackage{balance}
\usepackage{etoolbox}
\usepackage{mathtools}
\usepackage{amsfonts}
\usepackage{tablefootnote}
\usepackage{bbding}
\usepackage{float}
\usepackage{adjustbox}
\usepackage{caption}
\usepackage{times}
\usepackage[colorlinks, citecolor=blue]{hyperref}

\def\BibTeX{{\rm B\kern-.05em{\sc i\kern-.025em b}\kern-.08em
    T\kern-.1667em\lower.7ex\hbox{E}\kern-.125emX}}

\newcolumntype{o}{>{\columncolor{red!5}}c}
\newcolumntype{b}{>{\columncolor{blue!5}}c}
\newcolumntype{g}{>{\columncolor{lightgray!30}}c}
\newcolumntype{i}{>{\columncolor{red!15}}c}
\newcolumntype{n}{>{\columncolor{blue!15}}c}

\newcommand{\myparagraph}[1]{\vspace{1ex}\noindent\textbf{#1.}\hspace{1em}}

\providecommand{\sd}[1]{{\tiny\color{black!75}$\pm$#1}}

\definecolor{runnerup}{RGB}{253,236,222}
\definecolor{bestbg}{RGB}{248,203,168}
\definecolor{imprc}{RGB}{64,64,64}
\definecolor{dropc}{RGB}{62,72,84}
\definecolor{bestc}{RGB}{150,38,28}
\newcommand{\best}[1]{\cellcolor{bestbg}\textbf{#1}}
\newcommand{\na}{{\color{black!60}-}}
\newcommand{\second}[1]{\cellcolor{runnerup}#1}
\newcommand{\gbest}[1]{\underline{#1}}
\newcommand{\impr}[1]{{\itshape\color{imprc}#1}}

\definecolor{ourrow}{RGB}{236,243,251}
\definecolor{headc}{RGB}{232,232,232}
\newcommand{\hd}{\rowcolor{headc}}
\definecolor{grpc}{RGB}{0,0,0}
\definecolor{icllm}{RGB}{214,112,38}
\definecolor{ictime}{RGB}{46,110,170}
\definecolor{icoff}{RGB}{196,200,206}
\newcommand{\grouprow}[2]{\multicolumn{#1}{c}{\color{grpc}\textbf{\textit{#2}}}}
\newcommand{\ours}{}
\DeclareRobustCommand{\llmon}{\raisebox{-0.2em}{\includegraphics[height=0.95em]{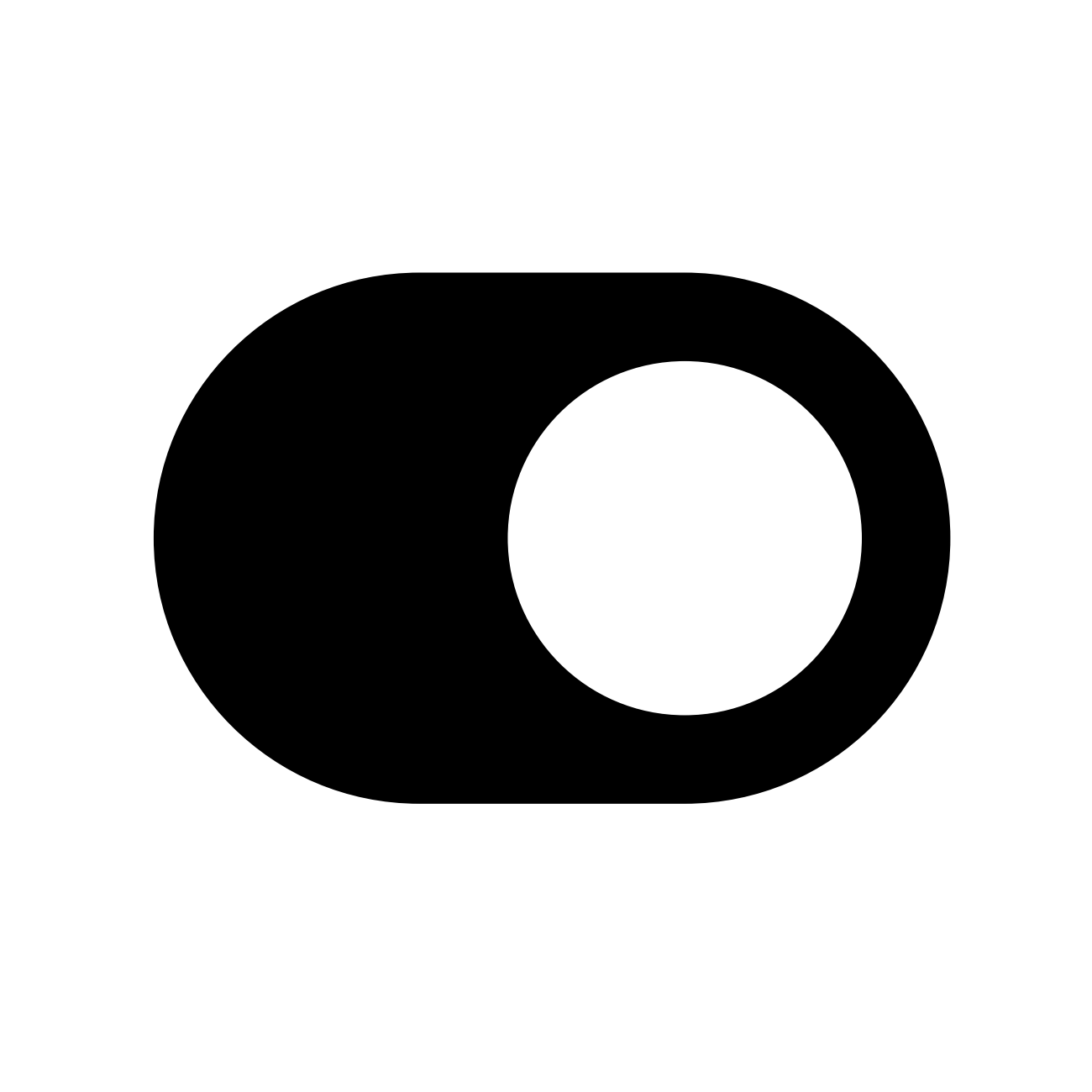}}}
\DeclareRobustCommand{\llmoff}{\raisebox{-0.2em}{\includegraphics[height=0.95em]{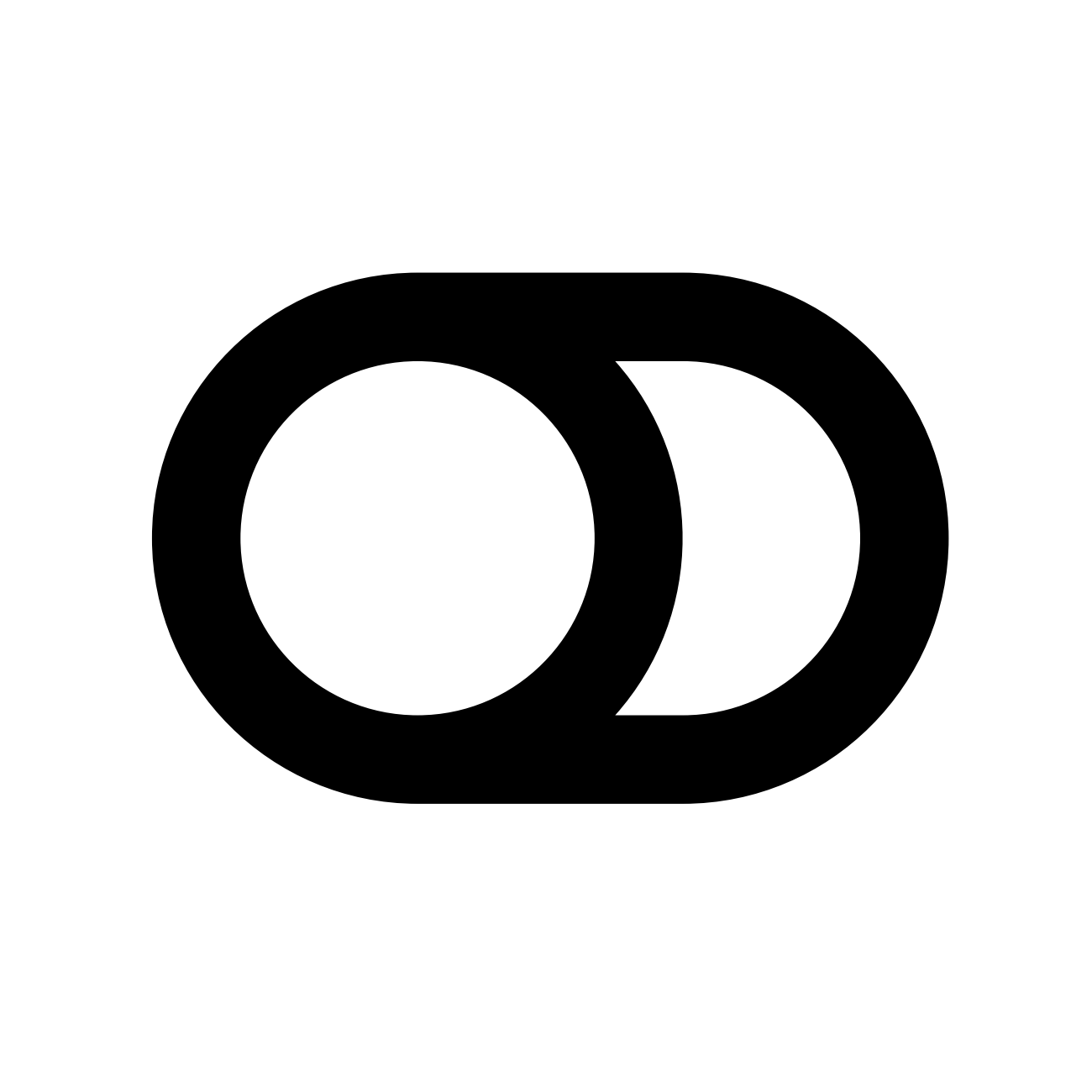}}}
\DeclareRobustCommand{\timeon}{\raisebox{-0.2em}{\includegraphics[height=0.95em]{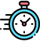}}}
\DeclareRobustCommand{\timeoff}{\raisebox{-0.2em}{\includegraphics[height=0.95em]{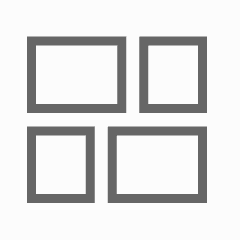}}}
\DeclareRobustCommand{\icimg}{\raisebox{-0.18em}{\includegraphics[height=0.95em]{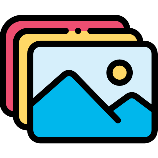}}}
\DeclareRobustCommand{\ictxt}{\raisebox{-0.18em}{\includegraphics[height=0.95em]{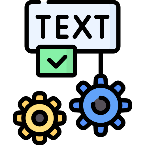}}}
\DeclareRobustCommand{\icaud}{\raisebox{-0.18em}{\includegraphics[height=0.95em]{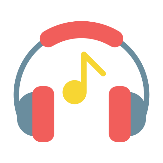}}}
\DeclareRobustCommand{\icvid}{\raisebox{-0.18em}{\includegraphics[height=0.95em]{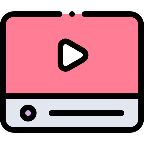}}}
\newcommand{\caps}[2]{\makebox[1.05em][c]{#1}\makebox[1.05em][c]{#2}\hspace{0.3em}}
\definecolor{c1}{HTML}{344C11}
\definecolor{c2}{HTML}{7e0f12}
\newcommand{\cmark}{{\textcolor{c1}\Checkmark}}
\newcommand{\xmark}{{\textcolor{c2}\XSolidBrush}}

\newcommand{\squishlist}{
 \begin{list}{$\bullet$}
 { \setlength{\itemsep}{0pt}
   \setlength{\parsep}{3pt}
   \setlength{\topsep}{3pt}
   \setlength{\partopsep}{0pt}
   \setlength{\leftmargin}{1.2em}
   \setlength{\labelwidth}{1em}
   \setlength{\labelsep}{0.6em}
 }
}
\newcommand{\squishend}{
 \end{list}
}

\DeclareRobustCommand{\our}{\textsf{EvoWildAlign}\xspace}

\newcommand{\mmea}{\textsf{MMEA}\xspace}
\newcommand{\TEA}{\textsf{TEA}\xspace}
\newcommand{\CDMEA}{\textsf{CDMEA}\xspace}
\newcommand{\EasyEA}{\textsf{EasyEA}\xspace}
\newcommand{\QUARTER}{\textsf{QUARTER}\xspace}
\newcommand{\MMChatAlign}{\textsf{MM-ChatAlign}\xspace}
\newcommand{\LGEA}{\textsf{LGEA}\xspace}
\newcommand{\HUMEA}{\textsf{HUMEA}\xspace}
\newcommand{\RULE}{\textsf{RULE}\xspace}

\DeclareRobustCommand{\MTransE}{\textsf{MTransE}\xspace}
\DeclareRobustCommand{\AlignE}{\textsf{AlignE}\xspace}
\DeclareRobustCommand{\BootEA}{\textsf{BootEA}\xspace}
\DeclareRobustCommand{\GCNAlign}{\textsf{GCN-Align}\xspace}
\DeclareRobustCommand{\RDGCN}{\textsf{RDGCN}\xspace}
\DeclareRobustCommand{\DualAMN}{\textsf{Dual-AMN}\xspace}
\DeclareRobustCommand{\Dualmatch}{\textsf{Dual-Match}\xspace}
\DeclareRobustCommand{\TEAGNN}{\textsf{TEA-GNN}\xspace}
\DeclareRobustCommand{\TREA}{\textsf{TREA}\xspace}
\DeclareRobustCommand{\STEA}{\textsf{STEA}\xspace}
\DeclareRobustCommand{\BERT}{\textsf{BERT}\xspace}

\DeclareRobustCommand{\FuAlign}{\textsf{FuAlign}\xspace}
\DeclareRobustCommand{\BERTINT}{\textsf{BERT-INT}\xspace}
\DeclareRobustCommand{\PARIS}{\textsf{PARIS}\xspace}
\DeclareRobustCommand{\SimpleHHEA}{\textsf{Simple-HHEA}\xspace}
\DeclareRobustCommand{\ChatEA}{\textsf{ChatEA}\xspace}

\DeclareRobustCommand{\MGTEA}{\textsf{MGTEA}\xspace}
\DeclareRobustCommand{\DynEA}{\textsf{DynEA}\xspace}

\newcommand{\DESAlign}{\textsf{DESAlign}\xspace}
\DeclareRobustCommand{\IBMEA}{\textsf{IBMEA}\xspace}

\DeclareRobustCommand{\hydra}{\textsf{HyDRA}\xspace}

\DeclareRobustCommand{\rmmea}{\textsf{rMMEA}\xspace}

\DeclareRobustCommand{\self}{\textsf{Self-Consistency}\xspace}

\DeclareRobustCommand{\lighttea}{\textsf{LightTEA}\xspace}

\DeclareRobustCommand{\adacoagentea}{\textsf{AdaCoAgentEA}\xspace}
\DeclareRobustCommand{\EVA}{\textsf{EVA}\xspace}
\DeclareRobustCommand{\MEAformer}{\textsf{MEAformer}\xspace}
\DeclareRobustCommand{\mmkgcot}{\textsf{MMKG-CoT}\xspace}
\DeclareRobustCommand{\mmkgrag}{\textsf{MMKG-RAG}\xspace}
\DeclareRobustCommand{\nativerag}{\textsf{Naive RAG}\xspace}
\DeclareRobustCommand{\selfrag}{\textsf{Self-RAG}\xspace}

\DeclareRobustCommand{\wildicewswiki}{\texttt{WildMTKGA(W-I)}\xspace}
\DeclareRobustCommand{\wildicewsyago}{\texttt{WildMTKGA(Y-I)}\xspace}
\DeclareRobustCommand{\icewswiki}{\texttt{ICEWS-WIKI}\xspace}

\DeclareRobustCommand{\dbpk}{\texttt{DBP15K (multi-modal)}\xspace}

\DeclareRobustCommand{\Beta}{\texttt{BETA}\xspace}
\DeclareRobustCommand{\fbdb}{\texttt{FB15K-DB15K}\xspace}
\DeclareRobustCommand{\fbyg}{\texttt{FB15K-YAGO15K}\xspace}

\begin{document}

\title{Taming the Wild Evolution: Aligning Multi-Modal Temporal Knowledge Graphs}

\author{Runhao~Zhao, Weixin~Zeng, Ziqian~Wang, Wentao~Zhang,~\IEEEmembership{Member,~IEEE}, Chong~Chen,~\IEEEmembership{Member,~IEEE}, Jiuyang~Tang,~\IEEEmembership{Member,~IEEE}, Yawen~Li, Xiang~Zhao, and Zhenghua~Chen,~\IEEEmembership{Senior~Member,~IEEE}%
\IEEEcompsocitemizethanks{
  \IEEEcompsocthanksitem Runhao Zhao, Weixin Zeng, Jiuyang Tang, and Xiang Zhao are with the National Key Laboratory of Big Data and Decision, National University of Defense Technology, Changsha, Hunan 410073, China (e-mail: \{runhaozhao, zengweixin13, jiuyang\_tang, xiangzhao\}@nudt.edu.cn).
  \IEEEcompsocthanksitem Ziqian Wang is with the Beijing Institute of Technology, Zhuhai, Guangdong 519088, China (e-mail: ziqianwang@bit.edu.cn).
  \IEEEcompsocthanksitem Wentao Zhang is with the Center for Machine Learning Research, Peking University, Beijing 100871, China (e-mail: wentao.zhang@pku.edu.cn).
  \IEEEcompsocthanksitem Chong Chen is with the Department of Computer Science and Technology, Tsinghua University, Beijing 100084, China (e-mail: cc17@mails.tsinghua.edu.cn).
  \IEEEcompsocthanksitem Yawen Li is with Beijing University of Posts and Telecommunications, Beijing 100876, China (e-mail: warmly0716@126.com).
  \IEEEcompsocthanksitem Zhenghua Chen is with the Institute for Infocomm Research (I$^2$R) and the Centre for Frontier AI Research (CFAR), Agency for Science, Technology and Research (A*STAR), Singapore 138632 (e-mail: \mbox{chen0832@e.ntu.edu.sg}).
}%
}

\markboth{Manuscript Submitted to IEEE Trans. Pattern Analysis \& Machine Intelligence; December~2026}%
{Zhao \MakeLowercase{\textit{et al.}}: Taming the Wild Evolution: Aligning Multi-Modal Temporal Knowledge Graphs}

\IEEEtitleabstractindextext{%
\begin{abstract}
\justifying
Multi-modal temporal knowledge graphs (MTKGs) store knowledge with multi-modal characteristics that evolve over time. In practice, MTKGs from different sources are often incomplete, making entity alignment essential for integrating distributed knowledge. However, existing alignment methods assume that the attributes of an entity are static or observed at the same time, whereas in MTKGs the multi-modal information of an entity (e.g., images, text, audio, and video) is recorded at different times and differs between sources.
Therefore, in this paper, we investigate the task of \emph{multi-modal temporal knowledge graph alignment (MTKGA)}, which aims to discover equivalent entities by reasoning over \emph{time-indexed multi-modal evidence streams}. In particular, the core challenge is \emph{temporal evidence evolution}. Because observations emerge, change, or disappear at different times in different MTKGs, the evidence of two equivalent entities is often not directly comparable and not equally reliable, so it is unclear \emph{when} entities should be compared and \emph{which evidence} should be trusted.
To address this, we propose \our, which reserves in-depth reasoning for the entities that need it. Through conditional projection space construction, \our first projects time-indexed multi-modal evidence into a comparable evolution hypergraph. Then, through uncertainty-driven selective decision, it estimates the alignment entropy of each modality layer, invokes cross-modal reasoning with a large language model (LLM) only for uncertain entities, and refines the alignments with temporal-structural evidence. This selective strategy handles missing modalities and temporal asynchrony while sparing most entities from LLM calls.
Furthermore, we construct two benchmarks spanning four modalities with temporally evolving evidence and compare \our with 37 baseline methods on three benchmarks. \our achieves the best Hits@1 on all benchmarks, with up to 33.3\% relative improvement over the strongest baseline on MTKGA, and resolves 71.4\% of the entities on \wildicewswiki without any LLM call.
\end{abstract}

}

\maketitle

\IEEEdisplaynontitleabstractindextext

\IEEEpeerreviewmaketitle

\begin{figure*}
\centering
\begin{minipage}[c]{0.46\textwidth}
\centering
\subfloat[An example of modality evolution of an entity across two MTKGs at different times.]{%
\includegraphics[width=\linewidth]{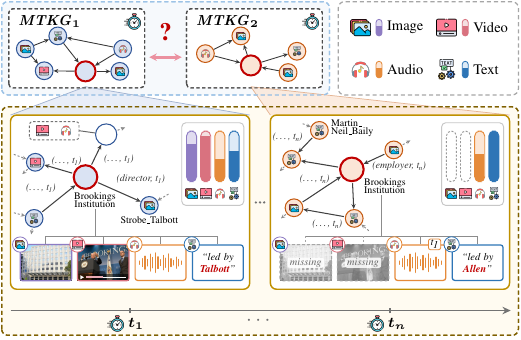}}
\end{minipage}%
\hfill
\begin{minipage}[c]{0.50\textwidth}
\centering
\subfloat[Modalities covered by different KGA datasets.
\protect\raisebox{-0.22em}{\protect\includegraphics[width=0.04\textwidth]{figures/time2.png}} indicates that the facts corresponding to the knowledge in this dataset change dynamically over time.]{%
\footnotesize
\renewcommand{\arraystretch}{1.4}
\setlength{\tabcolsep}{4pt}
\newcommand{\clk}{\makebox[1.25em][l]{\raisebox{-0.2em}{\includegraphics[height=1.05em]{figures/time2.png}}}}
\newcommand{\noclk}{\makebox[1.25em][l]{}}
\begin{tabularx}{0.95\linewidth}{X*{4}{>{\centering\arraybackslash}p{2.7em}}}
\toprule
\hd\textbf{Dataset} & \textbf{Image} & \textbf{Text} & \textbf{Audio} & \textbf{Video}\\
\midrule
\clk\Beta~\cite{adacoagentea,Zeng2024BenchmarkF} & \xmark & \cmark & \xmark & \xmark\\
\clk\icewswiki~\cite{simplehhea} & \xmark & \cmark & \xmark & \xmark\\
\noclk\dbpk~\cite{JAPE,EVA} & \cmark & \cmark & \xmark & \xmark\\
\noclk\fbdb~\cite{mmkg19,meaformer} & \cmark & \cmark & \xmark & \xmark\\
\noclk\fbyg~\cite{mmkg19,meaformer} & \cmark & \cmark & \xmark & \xmark\\
\midrule
\ours\clk\wildicewswiki\ \textbf{(Ours)} & \cmark & \cmark & \cmark & \cmark\\
\ours\clk\wildicewsyago\ \textbf{(Ours)} & \cmark & \cmark & \cmark & \cmark\\
\bottomrule
\end{tabularx}
}
\end{minipage}

\caption{Illustration of how the modalities of an entity evolve over time in (a), and the modalities included in each KGA dataset in (b).}
\label{figure::introduction}

\end{figure*}

\section{Introduction}\label{sec:intro}
\IEEEPARstart{M}{ulti-modal} and time-dependent data are pervasive in modern information systems~\cite{tois25hypermmdata,MTBVLDB25,MTBICDE24,DESAlign,MTD1}. Multi-modal temporal knowledge graphs (MTKGs) organize such data around entities~\cite{mtkgnn,MTKG2}, building on large-scale data and knowledge processing systems~\cite{SIGMOD04,SIGMOD05} and multi-modal knowledge graphs~\cite{MMKG-survey,meaformer,liang2024kgrsurvey}. Like a temporal knowledge graph (TKG), an MTKG stores facts as quadruples of the form \textit{(head entity, relation, tail entity, timestamp)}. It also attaches to each entity time-stamped observations in several modalities, such as images, text, audio, and video~\cite{MTKG2,mtkgemnlp,MTKGicme24}. These observations record how an entity changes. For example, a person's appearance changes across years, an organization's descriptions and logos change with rebranding, and an event is documented by different media at different stages. MTKGs therefore support information retrieval~\cite{ICLRRAG25,MMKG-survey}, recommendation~\cite{MTKGicme24,DBLP:conf/kdd/Wang00LC19-KGAT}, and natural language processing~\cite{mtkgemnlp,ICLRreasoning25,ziyang24}.

Despite their rich expressive power, MTKGs from different sources suffer from incompleteness. To integrate distributed multi-modal temporal observations and construct more comprehensive knowledge repositories, entity alignment across heterogeneous MTKGs is essential~\cite{unsupzeng21,adacoagentea}. However, most existing research on knowledge graph alignment~\cite{DESAlign,wsdm} is formulated under closed and simplified settings, which do not account for alignment under continuously changing entity evidence, including multi-modal attributes (e.g., images, text, videos, and audio).

In this work, we introduce an important task setting, i.e., \emph{\textbf{multi-modal temporal knowledge graph alignment (MTKGA)}}\footnote{The terms entity alignment (EA) and knowledge graph alignment (KGA) are used interchangeably in this paper, as EA is the primary focus of KGA given that entities (typically thousands or more) far outnumber relations (typically in the hundreds)~\cite{TREA,hydra25,Zeng2024BenchmarkF,ICDEea02,tois21}.}. Given two MTKGs constructed from heterogeneous sources, MTKGA aims to discover equivalent entities by leveraging \emph{time-indexed evidence} associated with entities, including observations recorded in different modalities (e.g., text, images, audio, and videos) at different time points (cf. Fig.~\ref{figure::introduction}(a)).

The core difficulty of MTKGA is that the evidence of an entity evolves, and it evolves differently in the two MTKGs. We refer to this property as \emph{temporal evidence evolution}. In the typical case of Fig.~\ref{figure::introduction}(a), MTKG$_1$ records the Brookings Institution at $t_1$ with images, video, audio, and text stating that it is led by Talbott, whereas MTKG$_2$ observes the institution only through audio recorded at $t_1$ and text recorded at $t_n$ stating that it is led by Allen. This case exposes two problems that do not arise in static or uni-modal alignment.
First, the evidence of the two entities is \emph{not directly comparable}. The two MTKGs observe the institution at different times and through different modalities, so comparing the two entities as a whole mixes observations from different periods. The images and video in MTKG$_1$ have no counterpart in MTKG$_2$, the two texts disagree only because they describe different periods, and only the audio at $t_1$ is directly comparable. An aligner must therefore decide \emph{when} and \emph{in which modality} two entities should be compared.
Second, the comparable evidence is \emph{not equally reliable}. Even within the shared periods and modalities, some observations are outdated, sparse, or noisy, and different modalities may favor different candidates. An aligner must therefore decide \emph{which} evidence to trust for each entity, and only the entities with such conflicts need deeper reasoning.

However, existing methods address neither problem. Specifically, multi-modal KGA methods fuse all modalities of an entity into one representation~\cite{DESAlign,meaformer}, which implicitly assumes that all modalities describe the entity at the same time. Meanwhile, temporal KGA methods use timestamps as structural or relational constraints~\cite{TREA,TEA-GNN,lightea,dualmatch,simplehhea,wsdm} and leave the evolution of modality evidence unmodeled. Recent LLM-based methods~\cite{chatea,mmchatalign} also treat entity attributes as time-invariant and apply LLM reasoning without deciding which entities and which evidence actually require it. Moreover, as Fig.~\ref{figure::introduction}(b) shows, existing KGA benchmarks lack temporally evolving multi-modal evidence, so these limitations have remained unexposed.

These two problems therefore call for a different view of alignment. Instead of fusing the full profile of each entity, an aligner should decide, for each entity, which time-modality views to compare and which of them to trust. Following this view, we propose \our, which formulates MTKGA as a \emph{selective decision problem over a time-modal conditional projection space}. Its two stages address the two problems in turn.
To make the evidence comparable, \emph{conditional projection space construction} retrieves candidate counterparts for each source entity, projects the observations of each candidate onto the timestamps and modalities it shares with the source entity, and organizes the projected observations into an evolution hypergraph whose layers correspond to modalities.
To decide which evidence to trust, \emph{uncertainty-driven selective decision} measures the alignment entropy of each modality layer on this hypergraph. An entity is aligned directly when its modality layers are all confident or jointly support the same candidate. Only when an uncertain entity lacks such support, for example because its layers favor conflicting candidates, does an LLM verify the time-aligned evidence. The verdicts are then combined with temporal-structural refinement, which bounds the influence of erroneous verdicts on pairwise decisions.

Furthermore, to address the lack of benchmarks for MTKGA, we construct two new datasets, \wildicewswiki and \wildicewsyago, and compare \our with 37 baseline methods. Existing methods reach at most 0.617 Hits@1 on these benchmarks, which shows the difficulty of MTKGA, whereas \our achieves the best results on both MTKGA benchmarks and a static multi-modal benchmark, with up to 33.3\% relative Hits@1 gain and an 85.3\% shorter runtime than the strongest LLM-based baseline, while resolving 71.4\% of the entities on \wildicewswiki without any LLM call.

\myparagraph{Contributions}
Our key contributions are as follows:

\squishlist
\item We formalize \emph{\textbf{multi-modal temporal knowledge graph alignment (MTKGA)}} and identify \emph{temporal evidence evolution} as its core challenge, which makes evidence incomparable across MTKGs and unequally reliable across modalities and time.

\item We propose \our, a two-stage framework that reformulates MTKGA as a selective decision problem over a time-modal conditional projection space, constructing an evolution hypergraph and performing uncertainty-driven selective decision. We show that time-invariant fusion becomes biased as asynchrony grows, that erroneous LLM verdicts have a bounded influence on pairwise decisions, and that the refinement converges geometrically under stable evidence.

\item We construct two MTKGA benchmarks and compare \our with 37 baseline methods on three benchmarks, verifying its effectiveness, efficiency, and generalization.

\squishend

\myparagraph{Organization} Sec.~\ref{sec:rel} reviews related work. Sec.~\ref{sec:scpro} introduces the preliminaries and formally defines the MTKGA task. Sec.~\ref{sec:framework} presents the \our framework in detail. Sec.~\ref{sec:exp} reports experimental results and analysis. Sec.~\ref{sec:con} concludes the paper.

\section{Related Work}\label{sec:rel}
Since direct studies on MTKGA remain limited, we review the following lines of research that inform our design.

\myparagraph{\emph{Alignment via Temporal Structural Modeling}}
This line of research focuses on integrating temporal information into the alignment process, treating time primarily as a structural constraint or a relational attribute~\cite{Zeng2024BenchmarkF,wsdm,nn25,TGA-EA,CTEA,TKGARP,kbstea23,eaaitea24,tea24}.
Early works like \TEAGNN~\cite{TEA-GNN} and \TREA~\cite{TREA} incorporate timestamps into graph neural encoders through time-aware attention to capture structural evolution. \textsf{Tem-EA}~\cite{Tem-EA} employs recurrent sequence models to aggregate temporal context, while \TEA~\cite{TEA} combines graph convolution with attention over time-aware attribute graphs to capture the evolution of topology.
To reduce the reliance on seed alignments and to handle heterogeneity, \Dualmatch~\cite{dualmatch} and \STEA~\cite{STEA} exploit temporal information to match entities, while \SimpleHHEA~\cite{simplehhea} and \lighttea~\cite{lightea} use auxiliary signals or label propagation. \textsf{TS-align}~\cite{tsalign24} measures the temporal similarity between entity histories, BERT-based methods combine contextual text representations with structural adaptation or multi-feature fusion~\cite{zhou2026unsuptea,bai2025jointtea}, and \textsf{QLGAN}~\cite{qlgan26} models temporal lineage dependencies with quantum-inspired graph attention.
More recently, LLMs have been introduced into the alignment of temporal and highly heterogeneous knowledge graphs. \ChatEA~\cite{chatea} brings LLM reasoning into the alignment process, \EasyEA~\cite{easyea} builds a training-free, end-to-end alignment pipeline on LLMs, and \QUARTER~\cite{quarter} encodes temporal knowledge graphs in quaternion space with LLM-extracted semantic features. \adacoagentea~\cite{adacoagentea} further introduces multi-agent collaboration to the alignment of highly heterogeneous knowledge graphs. While these methods effectively model time, they generally assume that entities possess only structural information or simplified textual attributes. They lack mechanisms to handle evolving high-dimensional evidence (e.g., time-variant images, videos, and audio), which limits their effectiveness in real-world alignment scenarios.

\myparagraph{\emph{Alignment via Multi-modal Evidence Fusion}}
This line of research aims to enhance entity alignment by aggregating heterogeneous observations (e.g., text and image) alongside structural data from multi-modal knowledge graphs (MMKGs).
Standard approaches typically employ static fusion mechanisms. Some techniques~\cite{mmkg19,MMEA,HMEA,MSNEA,icassp23mmkga} employ fixed-weight fusion strategies, while attention-based models~\cite{EVA,ACK-MMEA,dsea23} introduce trainable mechanisms to dynamically quantify modality importance. Graph-based methods~\cite{LoginMEA,XGEA,nnmmea24} leverage GNNs to aggregate cross-modal signals. Subsequent advances include dynamic pseudo-label generation~\cite{PSNEA,PCMEA}, diffusion-based augmentation~\cite{SimDiff}, contrastive learning~\cite{MCLEA}, missing-modality and noisy-modality handling~\cite{UMAEA,guoaaai26}, learning under noisy correspondences~\cite{rule26}, intra- and inter-modal interaction modeling~\cite{mimea26}, and multi-grained decision fusion~\cite{DMEAWWW26}. Among them, \MEAformer~\cite{meaformer} adaptively learns modality weights via transformer architectures, \HUMEA~\cite{humea} weights modalities for each entity with a hierarchical mixture of experts, \DESAlign~\cite{DESAlign} mitigates semantic inconsistency using Dirichlet energy, and \IBMEA~\cite{IBMEA} applies information bottleneck principles to filter spurious correlations. In addition, \CDMEA~\cite{sigir25mmea} investigates visual bias in multi-modal static KGA, and probing studies~\cite{probingvis23} analyze when visual context helps or harms alignment.
More recently, LLMs have been introduced into multi-modal entity alignment. \MMChatAlign~\cite{mmchatalign} reasons over embedding-based candidates with multi-modal LLMs, \LGEA~\cite{lgea} uses LLMs to filter irrelevant images and summarize attributes before fusion, and LLM-based fact generation~\cite{factgen} synthesizes missing neighboring entities and attributes for imbalanced cross-source alignment.
However, these methods, including recent LLM-based ones, typically restrict their scope to static text and image modalities~\cite{mmkgrcoling25,ifmmea25} and treat them as \emph{time-invariant} global descriptors. Ignoring the temporal evolution of entity attributes causes \emph{temporal blurring}, in which genuine changes in appearance or identity across periods are merged with conflicting evidence or filtered out as static noise.

\myparagraph{\emph{Uncertainty-aware and Adaptive Knowledge Retrieval}}
Deciding when to invoke costly reasoning over ambiguous evidence connects closely to adaptive knowledge retrieval, which investigates \emph{when} and \emph{whether} to invoke retrieval rather than applying it uniformly.
For example, FLARE~\cite{flare} triggers retrieval when LLMs generate tokens with low probability, and DRAGIN~\cite{dragin} further accounts for the importance and semantics of each token when deciding when to retrieve. SeaKR~\cite{seakr} reads uncertainty from the internal states of LLMs to decide when to retrieve and how to integrate the retrieved knowledge.
Similarly, Self-RAG~\cite{selfrag} trains LLMs to generate reflection tokens that assess their own knowledge sufficiency and decide on retrieval at inference time, while MIGRES~\cite{llms-know-what-they-need} prompts LLMs to identify missing information and retrieve it iteratively.
To avoid unreliable LLM self-assessment, SKR~\cite{self-knowledge} instead elicits the self-knowledge of LLMs with an external predictor to decide whether a question requires retrieval augmentation.
These methods, however, are designed for retrieval over static text corpora. They do not address evidence that evolves across time and modalities, nor do they model the structural dependencies between heterogeneous evidence streams.
Similarly, in the multi-modal KGA setting, modality-specific weights and correspondence reliability have been used to decide how much each evidence stream contributes~\cite{UMAEA,rule26,guoaaai26}, since fusing all available signals uniformly can amplify noise. Such reweighting, however, operates on time-invariant representations within a closed embedding space and cannot determine when explicit verification is needed across conflicting time periods.
Inspired by these paradigms, we extend the principle of selective invocation to \emph{multi-modal temporal knowledge graph alignment}. Unlike retrieval from a static text corpus or modality reweighting over time-invariant features, aligning entities across MTKGs requires reconciling evidence that is asynchronous in time, coupled with relational structure, and heterogeneous in modality. Whereas active retrieval methods run the LLM first and trigger retrieval from its internal uncertainty, \our computes per-modality alignment entropy on the evolution hypergraph before any LLM call and invokes the LLM only for uncertain entities whose top candidate no other modality layer corroborates.

\myparagraph{\emph{Real-World Challenge of Temporal Evidence Evolution}}
Recently, \DynEA~\cite{zhou2025entity} made a preliminary effort toward entity alignment specifically for MTKGs. However, this study primarily focuses on traditional text and image modalities under synchronized settings, and the aligned MTKGs originate from the same underlying KG source, which simplifies the challenges of real-world cross-source integration. In parallel, \hydra~\cite{hydra25} studies temporal knowledge graph alignment under heterogeneous temporal granularity with hypergraph-based retrieval. It targets uni-modal temporal knowledge graphs, where neither multi-modal evidence nor its asynchronous evolution across sources arises, so it addresses a different problem from MTKGA and is not directly comparable. Multi-modal temporal graphs have also been constructed from synchronized multi-view videos~\cite{vhakg24}, modeled for temporal forecasting~\cite{han2026mmtkg}, and learned with dictionary graph networks~\cite{liu2026modaltgl}, but within a single graph rather than across sources. MTKGA extends beyond these settings and introduces the problem of \emph{temporal evidence evolution}, where distinct modalities (e.g., image, video, audio, and text) emerge, evolve, and decay at different times across different MTKGs, and the amount of available evidence varies across time periods.

\section{Preliminaries}\label{sec:scpro}

\myparagraph{\emph{Multi-modal Temporal Knowledge Graph}}
A multi-modal temporal knowledge graph (MTKG) extends the traditional KG~\cite{SIGMOD02} with time-varying multi-modal information~\cite{mtkgnn,MTKG2}. In this work, it is formally defined as $\mathcal{G} = (\mathcal{E}, \mathcal{R}, \mathcal{F}, \mathcal{T}, \mathcal{M})$, where $\mathcal{E}$, $\mathcal{R}$, and $\mathcal{F}$ represent the entity set, relation set, and fact set, respectively, $\mathcal{T}$ denotes the timestamp set, and $\mathcal{M} = \{\text{image}, \text{text}, \text{audio}, \text{video}\}$ represents the set of modality types. Each entity $e \in \mathcal{E}$ is associated with a stream of time-indexed observations $\mathcal{O}(e) \subseteq \mathcal{X} \times \mathcal{T} \times \mathcal{M}$, where $\mathcal{X}$ is the space of raw contents and each observation $(x, \tau, m)$ consists of its raw content $x$, timestamp $\tau$, and modality $m$. The timestamps in $\mathcal{O}(e)$ form the set $\mathcal{T}(e)$, and the modality labels form the subset $\mathcal{M}(e) \subseteq \mathcal{M}$ of modality types observed for $e$. Facts in $\mathcal{F}$ are represented as temporal quadruples $(e_1, r, e_2, \tau) \in \mathcal{E} \times \mathcal{R} \times \mathcal{E} \times \mathcal{T}$, where $\tau$ indicates the temporal validity of the fact, capturing the dynamic evolution of knowledge over time. The superscripts $s$ and $t$ on entities (e.g., $e^s \in \mathcal{E}^s$ and $e^t \in \mathcal{E}^t$) denote the \emph{source} and \emph{target} MTKGs, respectively, and are distinct from the timestamp $\tau$.

\myparagraph{\emph{Multi-modal Temporal Knowledge Graph Alignment}}
Let $\mathcal{G}^{s} = (\mathcal{E}^{s}, \mathcal{R}^{s}, \mathcal{F}^{s}, \mathcal{T}^{s}, \mathcal{M}^{s})$ and $\mathcal{G}^{t} = (\mathcal{E}^{t}, \mathcal{R}^{t}, \mathcal{F}^{t}, \mathcal{T}^{t}, \mathcal{M}^{t})$ be two MTKGs with graph-level modality sets $\mathcal{M}^{s}, \mathcal{M}^{t} \subseteq \mathcal{M}$, and let $\mathcal{S}_{\mathrm{train}} \subseteq \mathcal{E}^{s} \times \mathcal{E}^{t}$ be a set of pre-aligned seeds. MTKGA aims to identify equivalent entities across $\mathcal{G}^{s}$ and $\mathcal{G}^{t}$, although equivalent entities generally differ in their timestamps $\mathcal{T}(e)$ and modalities $\mathcal{M}(e)$. Formally, the objective is to establish an alignment set $\hat{\mathcal{A}} = \{(e^{s}, e^{t}) \in \mathcal{E}^{s} \times \mathcal{E}^{t} \mid e^{s} \equiv e^{t}\}$ for the unaligned source entities, where $e^{s} \equiv e^{t}$ indicates that $e^{s}$ and $e^{t}$ refer to the same real-world entity~\cite{ICDEea05,VLDBea01,icde25ea,ZeroEA}.

\begin{figure*}
    \small
    \centering
    \includegraphics[width=1\textwidth]{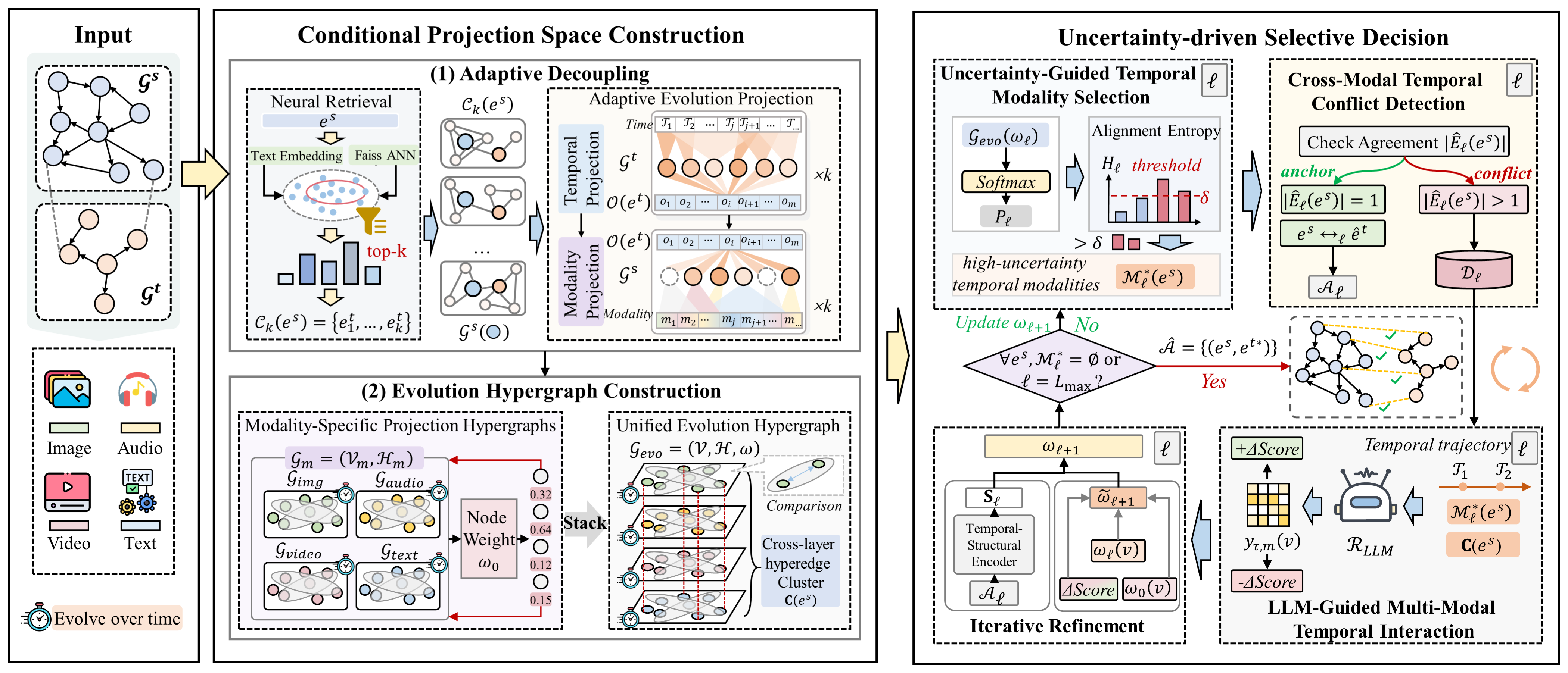}
    \caption{Overview of \our. Stage~I organizes time-indexed multi-modal observations into an evolution hypergraph that serves as the conditional projection space, and Stage~II performs uncertainty-driven selective decision over this hypergraph.}
    \label{fig:method1}
\end{figure*}

\section{Methodology}\label{sec:framework}
In this section, we present \our, which addresses the two problems in Sec.~\ref{sec:intro} by making evolving evidence comparable and deciding which evidence to trust.

\subsection{Framework Overview}\label{sec3:overview}

Fig.~\ref{fig:method1} gives an overview of the two stages of \our.

\myparagraph{\emph{Stage I: Conditional Projection Space Construction (Sec.~\ref{sec3:Hypergraph})}}
The first stage focuses on \emph{making evolving evidence comparable}, since the availability and granularity of time-indexed multi-modal observations differ across MTKGs and directly aggregating them biases alignment.
\our therefore reorganizes time-indexed multi-modal observations into an \emph{evolution hypergraph}, which serves as the conditional projection space.
Specifically, it restricts the comparison of each candidate pair to the timestamps and modalities shared by the two entities and organizes the retained evidence in a common hypergraph, so that heterogeneous observations become comparable across MTKGs.

\myparagraph{\emph{Stage II: Uncertainty-driven Selective Decision (Sec.~\ref{sec3:decision})}}
Since informative evidence may exist only in specific time periods or modalities, the second stage treats alignment as a \emph{decision-making problem under evolving evidence} on the evolution hypergraph.
Specifically, it identifies the modality layers whose alignment remains uncertain, detects cross-modal temporal conflicts across the observed modality layers, invokes the LLM reasoner on demand to resolve these conflicts, and feeds confident alignments back as anchors for temporal-structural refinement.

\subsection{Conditional Projection Space Construction}\label{sec3:Hypergraph}
In this stage, \our constructs the conditional projection space as an evolution hypergraph, which treats time as the organizing axis and modality as conditional evidence.
Here, the active periods and modalities of a source entity serve as the conditions, and the evidence of each candidate retained under these conditions forms its projection.
Specifically, adaptive decoupling (Sec.~\ref{sec3:decoupling}) retrieves candidate targets for each source entity and projects every candidate onto the time periods and modalities it shares with the source entity.
Evolution hypergraph construction (Sec.~\ref{sec3:hgc}) then organizes these projections into modality-specific layers linked by source entities.
The resulting space is neuro-symbolic, in which neural embeddings score the candidates inside each layer, whereas symbolic temporal intersections and modality labels determine which observations can be compared.

\subsubsection{Adaptive Decoupling}\label{sec3:decoupling}
Because evidence evolves \emph{asynchronously}, comparing two entities over all their evidence lets temporally irrelevant observations dominate the similarity, as Proposition~\ref{prop:m_bias} formalizes. \begin{proposition}[Bias of time-invariant fusion]\label{prop:m_bias}
For a modality $m$, let the expected similarity between observations of an entity and of its true counterpart at periods $\tau$ and $\tau'$ be $\phi_m(|\tau - \tau'|)$ with $\phi_m$ non-increasing, and let that of a non-matching candidate be $\bar{s}_m < \phi_m(0)$. Averaging over all observation pairs gives the expected margin $\mathbb{E}_g[\phi_m(g)] - \bar{s}_m$, which does not increase as the temporal gaps $g$ grow and becomes negative once $\mathbb{E}_g[\phi_m(g)] < \bar{s}_m$. Comparison within shared periods keeps the margin $\phi_m(0) - \bar{s}_m > 0$, and over $n$ independent shared pairs it ranks the non-matching candidate first with probability at most $\exp(-n(\phi_m(0) - \bar{s}_m)^2/8)$.
\end{proposition}
Adaptive decoupling (Fig.~\ref{fig:method1}) therefore compares \emph{conditional views} of entities, which retain only the evidence of each candidate pair within their shared periods and modalities.

\myparagraph{\emph{Neural Retrieval}}
Since constructing projections for all $|\mathcal{E}^s| \times |\mathcal{E}^t|$ entity pairs is prohibitively expensive, for each source entity $e^s \in \mathcal{E}^s$ we first retrieve its top-$k$ nearest neighbors from the target entity set $\mathcal{E}^t$ by approximate nearest-neighbor search over text embeddings with Faiss\footnote{\url{https://github.com/facebookresearch/faiss}}, forming the candidate set $\mathcal{C}_k(e^s) = \{e^t_1, \ldots, e^t_k\}$.
All subsequent steps operate on these $k$ candidates.

\myparagraph{\emph{Adaptive Evolution Projection}}
Retrieval narrows the candidate set, but each candidate is still described by all of its evidence, which may cover time periods and modalities absent from the source entity.
We therefore decouple each candidate into fine-grained projection instances.
Given the observation streams $\mathcal{O}(e)$ defined in Sec.~\ref{sec:scpro}, for a candidate pair $(e^s, e^t)$, two projection operators extract the evidence of $e^t$ that is consistent with the evolution of $e^s$:
\begin{itemize}
    \item \emph{Temporal projection} ($\Phi_{\tau}$) masks unrelated historical segments and retains only the evidence of $e^t$ at timestamps shared with $e^s$. Timestamps are first discretized to the coarser granularity of the two MTKGs, so that observations from the same period match even when the sources record them on different dates. With $\mathcal{T}(e)$ denoting the set of valid timestamps of an entity $e$ and $\mathcal{T}_{s,t} = \mathcal{T}(e^s) \cap \mathcal{T}(e^t)$ the timestamps shared by $e^s$ and $e^t$, the temporal projection is defined as
    \begin{equation}
        \tilde{\mathcal{O}}_{\mathcal{T}}(e^t \mid e^s) = \bigl\{ (x, \tau, m) \in \mathcal{O}(e^t) \mid \tau \in \mathcal{T}_{s,t} \bigr\}.
    \end{equation}
    The shared timestamp set $\mathcal{T}_{s,t}$ acts as a symbolic temporal constraint, computed directly from the timestamp index of each MTKG without learned parameters.

    \item \emph{Modality projection} ($\Phi_{m}$) handles missing modalities. Each observation $(x, \tau, m') \in \mathcal{O}(e^t)$ carries a discrete modality label $m'$ (e.g., image or text), and among the temporally projected observations, only those whose label matches a modality that $e^s$ also observes at the same timestamp are retained. Let $\mathcal{T}_m(e)$ denote the timestamps at which $e$ has observations in modality $m$, and $\mathcal{T}^m_{s,t} = \mathcal{T}_m(e^s) \cap \mathcal{T}_m(e^t)$. For each $m \in \mathcal{M}(e^s) \cap \mathcal{M}(e^t)$,
    \begin{equation}
        \tilde{\mathcal{O}}_{m}(e^t \mid e^s) = \{ (x, \tau, m) \in \mathcal{O}(e^t) \mid \tau \in \mathcal{T}^m_{s,t} \}.
    \end{equation}
\end{itemize}
Each candidate $e^t$ is thus decoupled into \emph{projection instances} $\{\tilde{\mathcal{O}}_m(e^t \mid e^s)\}_m$, i.e., its time- and modality-aligned views.

\subsubsection{Evolution Hypergraph Construction}\label{sec3:hgc}
To compare the candidates of a source entity within each modality and to link its modalities, we organize these instances into an evolution hypergraph $\mathcal{G}_{\mathrm{evo}} = (\mathcal{V}, \mathcal{H}, \omega)$ with node-hyperedge weights $\omega$ (Fig.~\ref{fig:method1}) in two steps.

\myparagraph{\emph{Modality-Specific Projection Hypergraphs}}
For each modality $m \in \mathcal{M}$, we first define a modality-specific layer $\mathcal{G}_m = (\mathcal{V}_m, \mathcal{H}_m)$ whose topology is determined by the validity of the projected evidence in modality $m$.
\begin{itemize}
    \item \emph{Projection nodes} ($\mathcal{V}_m$). A node $v^m_{e^t \mid e^s}$ is created for the triple $(e^s, e^t, m)$ if and only if the candidate $e^t$ retains valid evidence in modality $m$ after projection. It represents the projection instance $\tilde{\mathcal{O}}_{m}(e^t \mid e^s)$ and serves as the atomic unit of alignment decisions.\footnote{Within a fixed hyperedge $h_{e^s}^m$, we write $v_{e^t}$ (or $v$) for $v^m_{e^t \mid e^s}$.}

    \item \emph{Evolution hyperedges} ($\mathcal{H}_m$). For each source entity $e^s$, a source-side hyperedge $h_{e^s}^m$ groups its candidate nodes:
    \begin{equation}
        h_{e^s}^m = \bigl\{ v^m_{e^t \mid e^s} \mid e^t \in \mathcal{C}_k(e^s),\ \tilde{\mathcal{O}}_{m}(e^t \mid e^s) \neq \emptyset \bigr\}.
    \end{equation}
    Symmetrically, the nodes of a target entity $e^t$ for all source entities that retrieve it form a target-side hyperedge $h_{e^t}^m = \{ v^m_{e^t \mid e^s} \in h_{e^s}^m \mid e^s \in \mathcal{E}^s \}$, so that every node lies in one source-side and one target-side hyperedge. The node set of modality $m$ is $\mathcal{V}_m = \bigcup_{e^s \in \mathcal{E}^s} h_{e^s}^m$, and $\mathcal{H}_m$ contains all non-empty source-side and target-side hyperedges.
    To integrate multi-modal neural priors, each node in a hyperedge is weighted by modality-specific embedding similarity. We employ ImageBind~\cite{ImageBind} to extract a modality-$m$ embedding $f_m(\cdot)$ and initialize the weight as the cosine similarity between the source entity and the projected candidate:
    \begin{equation}\label{eq:omega_init}
        \omega_0(v_{e^t} \mid h_{e^s}^m) = \frac{f_m(e^s \mid e^t) \cdot f_m(e^t \mid e^s)}{\|f_m(e^s \mid e^t)\| \, \|f_m(e^t \mid e^s)\|},
    \end{equation}
    where $f_m(e^s \mid e^t)$ and $f_m(e^t \mid e^s)$ aggregate the embeddings of the observations of $e^s$ and $e^t$ in modality $m$ at their shared timestamps $\mathcal{T}^m_{s,t}$. Hence, $\omega_0$ measures modality-specific similarity only over evidence that satisfies both the temporal and the modality constraints.

\begin{algorithm}[t]
\caption{Conditional Projection Space Construction}
\label{alg:stage1}
\small
\Input{MTKGs $\mathcal{G}^s, \mathcal{G}^t$ with observation streams $\mathcal{O}(\cdot)$; candidate size $k$; encoders $\{f_m\}$}
\Output{Evolution hypergraph $\mathcal{G}_{\mathrm{evo}} = (\mathcal{V}, \mathcal{H}, \omega_0)$}
\ForEach{$e^s \in \mathcal{E}^s$}{
  $\mathcal{C}_k(e^s) \leftarrow$ top-$k$ targets of $e^s$ by Faiss \tcp*[r]{retrieval}
  $h^m_{e^s} \leftarrow \emptyset$ for all $m \in \mathcal{M}$\;
  \ForEach{$e^t \in \mathcal{C}_k(e^s)$}{
    $\tilde{\mathcal{O}}_{\mathcal{T}}(e^t \mid e^s) \leftarrow$ observations of $e^t$ at $\tau \in \mathcal{T}_{s,t}$ \tcp*[r]{$\Phi_\tau$}
    \ForEach{$m \in \mathcal{M}(e^s) \cap \mathcal{M}(e^t)$}{
      $\tilde{\mathcal{O}}_{m}(e^t \mid e^s) \leftarrow$ those labeled $m$ at $\mathcal{T}^m_{s,t}$ \tcp*[r]{$\Phi_m$}
      \If{$\tilde{\mathcal{O}}_{m}(e^t \mid e^s) \neq \emptyset$}{
        add $v^m_{e^t \mid e^s}$ to $h^m_{e^s}$; set $\omega_0$ by Eq.~\eqref{eq:omega_init}\;
      }
    }
  }
  $\mathbf{C}(e^s) \leftarrow \{ h^m_{e^s} \neq \emptyset \}$ \tcp*[r]{cross-layer cluster}
}
group the nodes of each $e^t$ into $h^m_{e^t}$ for all $m$ \tcp*[r]{target-side}
\Return{$\mathcal{G}_{\mathrm{evo}}$}
\end{algorithm}

\end{itemize}

\myparagraph{\emph{Unified Evolution Hypergraph}}
The modality-specific layers are then stacked into $\mathcal{G}_{\mathrm{evo}}$, whose node and hyperedge sets are the disjoint unions $\mathcal{V} = \bigsqcup_{m} \mathcal{V}_m$ and $\mathcal{H} = \bigsqcup_{m} \mathcal{H}_m$.

These layers are further connected through the identity of the source entities. We define the \emph{cross-layer hyperedge cluster} of a source entity $e^s$ as the set of its non-empty hyperedges:
\begin{equation}
    \mathbf{C}(e^s) = \bigl\{ h_{e^s}^m \mid m \in \mathcal{M},\ h_{e^s}^m \neq \emptyset \bigr\}.
\end{equation}

Unlike independent pairwise scoring, this structure turns alignment into a \emph{hypergraph interaction} task. The candidates of $e^s$ compete within its source-side hyperedge, the source entities that retrieve $e^t$ compete within its target-side hyperedge during pseudo-anchor selection (Eq.~\eqref{eq:anchor}), and different modalities are linked through the cluster $\mathbf{C}(e^s)$ and temporal-structural refinement (Eq.~\eqref{eq:struct_fuse}).
The resulting hypergraph with its initial weights $\omega_0$ constitutes the conditional projection space of Stage~II, and Algorithm~\ref{alg:stage1} summarizes its construction.

\subsection{Uncertainty-driven Selective Decision}\label{sec3:decision}
The initial weights $\omega_0$ capture modality-specific similarity on the evolution hypergraph, but they neither account for cross-modal conflicts caused by asynchronous evidence evolution nor indicate which modalities carry informative evidence for a given entity.

To this end, Stage~II iteratively measures the alignment uncertainty of each modality layer (Sec.~\ref{sec3:entropy}), selects the uncertain layers (Sec.~\ref{sec3:select}), detects cross-modal temporal conflicts (Sec.~\ref{sec3:conflict}), verifies uncertain, uncorroborated entities with the LLM (Sec.~\ref{sec3:llm}), and refines the hyperedge weights with the verdicts and temporal-structural evidence (Sec.~\ref{sec3:refine}).
Throughout Stage~II, $\mathcal{E}^s$ denotes the source entities not covered by $\mathcal{S}_{\mathrm{train}}$, and Algorithm~\ref{alg:selective} summarizes the full procedure.

\subsubsection{Alignment Entropy}\label{sec3:entropy}
Inspired by graph-based uncertainty quantification for LLMs~\cite{ECMLPKDD25uncer}, we describe the alignment state at iteration $\ell$ by the probability distribution of candidate alignments on the hypergraph.
For a source entity $e^s$ and a modality layer $m$, the probability that a projection node $v \in h_{e^s}^m$ is the correct alignment is
\begin{equation}\label{eq:prob}
    P_\ell(v \mid e^s, m) = \frac{\exp\bigl(\beta\,\omega_\ell(v \mid h_{e^s}^m)\bigr)}{\sum_{v' \in h_{e^s}^m} \exp\bigl(\beta\,\omega_\ell(v' \mid h_{e^s}^m)\bigr)},
\end{equation}
where the inverse temperature $\beta > 0$ sharpens the distribution over the cosine-scale weights.

To quantify the uncertainty of time-conditioned evidence within each modality layer, we employ the \emph{alignment entropy}:
\begin{equation}\label{eq:entropy}
    H_\ell(e^s, m) = - \sum_{v \in h_{e^s}^m} P_\ell(v \mid e^s, m) \log P_\ell(v \mid e^s, m).
\end{equation}
Here $\log$ is the natural logarithm. Higher entropy reflects weaker separation among the candidates, meaning that the evidence in modality $m$ cannot distinguish them, for example because it is sparse, outdated, or ambiguous.

Furthermore, we measure the global alignment uncertainty by the weighted entropy over the non-empty hyperedges, which Stage~II aims to reduce so that true matches stand out clearly:
\begin{equation}\label{eq:global_obj}
    \mathcal{J}_\ell(\mathcal{G}_{\mathrm{evo}}) = \sum_{e^s \in \mathcal{E}^s} \sum_{h_{e^s}^m \in \mathbf{C}(e^s)} \alpha_m H_\ell(e^s, m),
\end{equation}
where $\alpha_m$ is the dataset-level prior weight of modality $m$, obtained by applying a softmax over $\mathcal{M}$ to the coverage ratio $|\{e^s \in \mathcal{E}^s \mid m \in \mathcal{M}(e^s)\}| / |\mathcal{E}^s|$.
Modalities observed for more entities thus receive higher prior weights, while instance-level reliability is adapted for each entity through the evolving weights $\omega_\ell$, without requiring additional supervision.

\begin{algorithm}[t]
\caption{Uncertainty-driven Selective Decision}
\label{alg:selective}
\small
\Input{$\mathcal{G}_{\mathrm{evo}}$ with initial weights $\omega_0$; seed set $\mathcal{S}_{\mathrm{train}}$; threshold $\delta$; inverse temperature $\beta$; modality weights $\{\alpha_m\}$; cap $L_{\max}$; coefficients $\lambda, \mu$}
\Output{Alignment set $\hat{\mathcal{A}}$}
\For{$\ell \leftarrow 0$ \KwTo $L_{\max}-1$}{
  $P_\ell, H_\ell \leftarrow$ Eqs.~\eqref{eq:prob}--\eqref{eq:entropy} on $\omega_\ell$ \tcp*[r]{entropy}
  \ForEach{$e^s \in \mathcal{E}^s$}{
    $\mathcal{M}^{*}_\ell(e^s) \leftarrow$ Eq.~\eqref{eq:uncertain_mod} \tcp*[r]{selection}
  }
  \If{$\mathcal{M}^{*}_\ell(e^s) = \emptyset,\ \forall e^s \in \mathcal{E}^s$}{
    \textbf{break}
  }
  $\mathcal{D}_\ell, \mathcal{A}_\ell, w_\ell \leftarrow$ Eqs.~\eqref{eq:decision_set}, \eqref{eq:anchor}, \eqref{eq:anchor_weight} \tcp*[r]{conflict}
  \ForEach{$e^s \in \mathcal{D}_\ell$}{
    $\{\Delta\mathrm{Score}_m(e^s, \cdot)\}_{m \in \mathcal{M}^{*}_\ell(e^s)} \leftarrow \mathcal{R}_{\mathrm{LLM}}\bigl(\mathbf{C}(e^s), \mathcal{M}^{*}_\ell(e^s)\bigr)$ \tcp*[r]{Eq.~\eqref{eq:score_agg}}
  }
  $\tilde{\omega}_{\ell+1} \leftarrow$ Eq.~\eqref{eq:omega_fuse}\;
  $\mathbf{S}_\ell \leftarrow$ temporal-structural encoder on $(\mathcal{A}_\ell, w_\ell)$ \tcp*[r]{refinement}
  $\omega_{\ell+1} \leftarrow$ Eq.~\eqref{eq:struct_fuse}\;
}
$\hat{\mathcal{A}} \leftarrow \bigl\{ (e^s, e^{t*}) \mid e^s \in \mathcal{E}^s \bigr\}$ via Eq.~\eqref{eq:final_vote} on the final weights $\omega^*$\;
\Return{$\hat{\mathcal{A}}$}
\end{algorithm}

\subsubsection{Uncertainty-Guided Temporal Modality Selection}\label{sec3:select}
Invoking semantic reasoning for every entity is costly and unnecessary, since many entities already have unambiguous time-aligned evidence.
Therefore, to reduce $\mathcal{J}_\ell(\mathcal{G}_{\mathrm{evo}})$ (Eq.~\eqref{eq:global_obj}) efficiently under fluctuating modality availability, \our inspects the alignment entropy of each modality layer in $\mathbf{C}(e^s)$ and selects the \emph{high-uncertainty temporal modalities}:
\begin{equation}\label{eq:uncertain_mod}
    \mathcal{M}^{*}_\ell(e^s) = \bigl\{ m \mid h_{e^s}^m \in \mathbf{C}(e^s),\ H_\ell(e^s, m) > \delta \bigr\},
\end{equation}
where $\delta > 0$ is an entropy threshold.
Entities with $\mathcal{M}^{*}_\ell(e^s) = \emptyset$ already have confident alignment distributions in all observed modalities and bypass LLM interaction, whereas for the remaining entities, conflict detection compares all observed layers, and only the uncertain layers are passed to the LLM.
The threshold also bounds the error of the entities that bypass the LLM.
\begin{proposition}[Entities resolved without the LLM]\label{prop:m_risk}
A layer with $H_\ell(e^s, m) \leq \delta$ assigns a probability of at least $e^{-\delta}$ to its top candidate. Let $\mathcal{B}$ contain the source entities whose layers are all confident and rank the same candidate first at termination, and call the layer distributions $\kappa$-calibrated on $\mathcal{B}$ if the fraction of entities in $\mathcal{B}$ whose common top candidate is correct is at least the average over $\mathcal{B}$ of the smallest probability that a layer assigns to this candidate, minus $\kappa$. Then the entities in $\mathcal{B}$ are misaligned at a rate of at most $1 - e^{-\delta} + \kappa$.
\end{proposition}

\subsubsection{Cross-Modal Temporal Conflict Detection}\label{sec3:conflict}
Because entity evidence evolves asynchronously across MTKGs, different modalities often capture informative observations in different time periods and may therefore support different target candidates.
To identify entities affected by such cross-modal temporal inconsistency, we examine the agreement among the modality layers in $\mathbf{C}(e^s)$.
Let $\hat{E}_\ell(e^s)$ denote the set of target entities ranked first by these layers at iteration $\ell$, i.e., the candidates with the highest $P_\ell(v \mid e^s, m)$ in each $h_{e^s}^m \in \mathbf{C}(e^s)$, with ties broken by a fixed candidate order.
A \emph{cross-modal temporal conflict} arises when $|\hat{E}_\ell(e^s)| > 1$, i.e., different modalities favor different candidates.
Combining modality uncertainty with cross-modal disagreement, we obtain the set of entities routed to LLM interaction:
\begin{equation}\label{eq:decision_set}
    \mathcal{D}_\ell = \bigl\{ e^s \!\in\! \mathcal{E}^s \mid \mathcal{M}^{*}_\ell(e^s) \neq \emptyset,\ \bigl(|\hat{E}_\ell(e^s)| > 1 \,\text{or}\, |\mathbf{C}(e^s)| = 1\bigr) \bigr\}.
\end{equation}

Entities outside $\mathcal{D}_\ell$ bypass LLM interaction and rely on the hypergraph weights together with the temporal-structural refinement in Sec.~\ref{sec3:refine}. This routing reserves the LLM for entities in which some layer cannot discriminate its candidates and no other layer corroborates the same candidate, because confident layers resolve their disagreement through the modality-weighted vote in Eq.~\eqref{eq:final_vote}, and agreeing layers already support a shared candidate.
Let $\sigma_\ell(e^s, e^t) = \sum_{m \in \mathcal{M}_{s,t}} \alpha_m \omega_\ell(v_{e^t} \mid h_{e^s}^m) / \sum_{m \in \mathcal{M}_{s,t}} \alpha_m$ denote the aggregated alignment score over the set $\mathcal{M}_{s,t}$ of layers that contain a node of $e^t$, which falls back to the retrieval similarity of Sec.~\ref{sec3:decoupling} when $\mathcal{M}_{s,t} = \emptyset$. The current prediction for $e^s$ is $\hat{e}^t_\ell(e^s) = \arg\max_{e^t \in \mathcal{C}_k(e^s)} \sigma_\ell(e^s, e^t)$.

\subsubsection{LLM-Guided Multi-Modal Temporal Interaction}\label{sec3:llm}
For an entity $e^s \in \mathcal{D}_\ell$, feature similarity within isolated snapshots cannot distinguish genuine temporal evolution, such as a person's changing appearance or an organization's rebranding across years, from spurious matches with different entities.
To resolve such conflicts, we invoke an LLM as a \emph{cross-modal temporal reasoner} $\mathcal{R}_{\mathrm{LLM}}$ over the cluster $\mathbf{C}(e^s)$.
Specifically, the time-aligned observations of the uncertain modalities $\mathcal{M}^{*}_\ell(e^s)$ are arranged chronologically into a temporal trajectory together with the temporal facts of both entities across all periods. The reasoner can thus relate a record at $t_1$ in one MTKG to a later record at $t_n$ in the other, such as a change of leadership, while its verdicts are written back at the shared timestamps. When $\mathcal{R}_{\mathrm{LLM}}$ is instantiated with an omni-modal model, image, audio, and video observations are provided in their native modalities with their timestamps; other LLMs can be used by converting these observations into time-indexed descriptions.
This trajectory is paired with the candidate list and the current weights $\{\omega_\ell(v \mid h_{e^s}^m)\}_{v}$.
Reasoning jointly over timestamps and modalities in a single pass, $\mathcal{R}_{\mathrm{LLM}}$ judges whether the observations of $e^s$ and each candidate form a coherent evolutionary trajectory of the same real-world entity.

To make each judgment traceable to the evolution hypergraph, $\mathcal{R}_{\mathrm{LLM}}$ verifies the projection instances constructed in Stage~I.
For each candidate $v = v_{e^t}$, $\mathcal{R}_{\mathrm{LLM}}$ assigns a verdict $y_{\tau,m}(v) \in \{-1, 0, 1\}$ to every uncertain modality $m \in \mathcal{M}^{*}_\ell(e^s)$ and shared timestamp $\tau \in \mathcal{T}^m_{s,t}$, indicating that the observations of $e^s$ and $e^t$ at $\tau$ in modality $m$ contradict each other, are inconclusive, or support the match, respectively.
Averaging the verdicts over time gives a calibration score per uncertain modality
\begin{equation}\label{eq:score_agg}
    \Delta\mathrm{Score}_m(e^s, v) = \frac{1}{|\mathcal{T}^m_{s,t}|} \sum_{\tau \in \mathcal{T}^m_{s,t}} y_{\tau,m}(v), \qquad m \in \mathcal{M}^{*}_\ell(e^s),
\end{equation}
which is written back to the hyperedge $h_{e^s}^m$ of the same modality. Each verdict is thus tied to a timestamp and a modality of the evolution hypergraph, and a noisy modality does not dilute the verdicts of the others.
All verdicts for $e^s$ are produced in one structured response, so each entity in $\mathcal{D}_\ell$ needs one LLM call.

\subsubsection{Iterative Refinement}\label{sec3:refine}
To suppress local reasoning noise on sparse entities and to propagate resolved alignments to neighboring entities, each iteration ends with a two-step bounded refinement of the hyperedge weights.
Since the second step is supervised by pseudo-anchors, i.e., current predictions reliable enough to guide the temporal-structural encoder, we first define them.
To prevent errors from propagating through the encoder, they are admitted only when the evidence is confident, consistent, and stable:
\begin{equation}\label{eq:anchor}
\begin{aligned}
    \mathcal{A}_\ell = {}& \mathcal{S}_{\mathrm{train}} \cup \bigl\{ (e^s, \hat{e}^t) \mid \mathcal{M}^{*}_\ell(e^s) = \emptyset,\ \hat{E}_\ell(e^s) = \{\hat{e}^t\}, \\
    & \quad e^s \leftrightarrow_\ell \hat{e}^t,\ \bigl(\ell = 0 \lor \hat{e}^t = \hat{e}^t_{\ell-1}(e^s)\bigr) \bigr\},
\end{aligned}
\end{equation}
where $e^s \leftrightarrow_\ell \hat{e}^t$ denotes mutual top-1 matching, i.e., $e^s$ also attains the highest $\sigma_\ell(\cdot, \hat{e}^t)$ within the target-side hyperedges of $\hat{e}^t$, which enforces one-to-one anchors~\cite{BootEA}.
The first two conditions require all modality layers of $e^s$ to be confident and to agree on the same candidate, and the last condition requires the prediction to be stable across iterations.
At $\ell = 0$, the stability condition is vacuous, so the initial pseudo-anchors are the pairs whose Stage~I evidence is already confident and consistent across modalities.
Since $\mathcal{A}_\ell$ is recomputed at every iteration, a pseudo-anchor that violates any condition later is removed.
Each pseudo-anchor is further weighted by its confidence
\begin{equation}\label{eq:anchor_weight}
    w_\ell(e^s, \hat{e}^t) = \sum_{h_{e^s}^m \in \mathbf{C}(e^s)} \alpha_m P_\ell(v_{\hat{e}^t} \mid e^s, m) \Big/ \sum_{h_{e^s}^m \in \mathbf{C}(e^s)} \alpha_m.
\end{equation}
In contrast, training seeds have unit weight, so less confident pseudo-anchors exert less influence on the encoder.

First, the calibration score is combined with the current weight\footnote{Since $e^s$ and $m$ are fixed within a hyperedge, we abbreviate $\omega_\ell(v \mid h_{e^s}^m)$ as $\omega_\ell(v)$ in Eqs.~\eqref{eq:omega_fuse}--\eqref{eq:struct_fuse}.} and anchored by the Stage~I similarity in Eq.~\eqref{eq:omega_init}:
\begin{equation}\label{eq:omega_fuse}
\begin{aligned}
    \tilde{\omega}_{\ell+1}(v) = {}& (1-\lambda)\,\omega_0(v) \\
    & + \lambda\,\Pi_{[-1,1]}\bigl(\omega_{\ell}(v) + \Delta\mathrm{Score}_m(e^s, v)\bigr),
\end{aligned}
\end{equation}
where $\Pi_{[-1,1]}(\cdot)$ denotes projection onto $[-1, 1]$, and $\lambda \in [0,1]$ balances LLM-guided cross-modal temporal reasoning against the modality-specific neural prior. A layer that is not verified at iteration $\ell$ keeps its most recent calibration score, and a layer that has never been verified uses $\Delta\mathrm{Score}_m = 0$, so that resolved conflicts are retained while Eq.~\eqref{eq:omega_fuse} keeps every weight anchored to the Stage~I prior.
Second, supervised by the anchor set $\mathcal{A}_\ell$ with the weights in Eq.~\eqref{eq:anchor_weight}, a temporal-structural encoder captures periodic timestamp patterns and relational neighborhood structure~\cite{simplehhea} and yields normalized structural similarities $\mathbf{S}_\ell(e^s, e^t)$, which refine the weights as
\begin{equation}\label{eq:struct_fuse}
    \omega_{\ell+1}(v_{e^t}) = (1-\mu)\,\tilde{\omega}_{\ell+1}(v_{e^t}) + \mu\,\mathbf{S}_\ell(e^s, e^t),
\end{equation}
where $\mu \in [0, 1]$ controls the contribution of the temporal-structural similarities.
This refinement admits a variational interpretation, in which $P_{\ell+1}$ is the unique closed-form minimizer of a KL-regularized objective over each hyperedge, balancing the Stage~I prior, the current state, and the structural evidence while incorporating the projected LLM increment.
The projection $\Pi_{[-1,1]}$ bounds the LLM as follows.
\begin{proposition}[Bounded LLM influence and convergence]\label{prop:m_bound}
Let $c_1 = \lambda(1-\mu) < 1$ and $\gamma_\ell(v, v') = \log\bigl(P_\ell(v)/P_\ell(v')\bigr)$ for $v, v' \in h_{e^s}^m$. Each update changes $\gamma_{\ell+1}(v, v')$ by at most $2\beta c_1$ beyond the contributions of the Stage~I prior and the structural similarities, so an erroneous LLM verdict cannot overturn a top candidate whose combined prior and structural margin exceeds $2\beta c_1$. Once the calibration scores and the structural similarities stop changing, the weights converge geometrically at rate $c_1$ to a unique fixed point from any initial weights in $[-1,1]$.
\end{proposition}

The loop terminates once no modality layer remains uncertain, i.e., $\mathcal{M}^{*}_\ell(e^s) = \emptyset$ for all $e^s \in \mathcal{E}^s$, or when $L_{\max}$ iterations are reached.
After termination, a source entity whose layers rank the same candidate first is aligned to that candidate. Every other source entity is aligned by $\sigma^*$, i.e., $\sigma_\ell$ on the final weights $\omega^*$:
\begin{equation}\label{eq:final_vote}
    e^{t*} = \arg\max_{e^t \in \mathcal{C}_k(e^s)}\; \sigma^*(e^s, e^t),
\end{equation}
which averages the weights of a candidate over the layers that observe it, so that a missing modality is never penalized.

Since each entity in $\mathcal{D}_\ell$ requires a single LLM call per iteration, the total number of LLM calls is bounded by $\sum_{\ell}|\mathcal{D}_\ell| \le L_{\max}|\mathcal{E}^s|$, and, more tightly, by the number of uncorroborated entities and the remaining uncertainty.

\begin{table}[t]
	\centering
\scriptsize
	\caption{Detailed statistics of the datasets used in our experiments~\cite{simplehhea,sun20,mmkg19}. Temp.\ denotes temporal knowledge, and \icimg, \ictxt, \icaud, and \icvid\ denote the image, text, audio, and video modalities, respectively. \#Pairs is the number of aligned entity pairs. A rule separates the static multi-modal and MTKGA datasets.}
	\label{tab:stats}
	\setlength{\tabcolsep}{4.1pt}
	\begin{tabular}{l l r r c cccc}
		\toprule
		\hd\multicolumn{2}{c}{\bfseries Dataset} & \multicolumn{2}{c}{\bfseries Scale} & & \multicolumn{4}{c}{\bfseries Modality} \\
		\noalign{{\color{headc}\hrule height 3pt}\vskip -3pt}\cmidrule[\lightrulewidth](lr){1-2}\cmidrule[\lightrulewidth](lr){3-4}\cmidrule[\lightrulewidth](lr){6-9}
		\hd\bfseries Benchmark & \bfseries KG & \bfseries \#Facts & \bfseries \#Pairs & \multirow{-2}{*}{\bfseries Temp.} & \icimg & \ictxt & \icaud & \icvid \\
		\midrule

		\multirow{2}{*}{\textbf{\fbdb}} & FB & 621,608 & \multirow{2}{*}{12,846} & \multirow{2}{*}{\xmark} & \multirow{2}{*}{\cmark} & \multirow{2}{*}{\cmark} & \multirow{2}{*}{\xmark} & \multirow{2}{*}{\xmark} \\
& DB       & 137,277 & & & & & & \\
        \midrule

		\multirow{2}{*}{\textbf{\wildicewswiki}} & WIKI & 196,117 & \multirow{2}{*}{4,978} & \multirow{2}{*}{\cmark} & \multirow{2}{*}{\cmark} & \multirow{2}{*}{\cmark} & \multirow{2}{*}{\cmark} & \multirow{2}{*}{\cmark} \\

& ICEWS & 3,527,053 & & & & & & \\
        \addlinespace[2pt]

		\multirow{2}{*}{\textbf{\wildicewsyago}} & YAGO & 107,018 & \multirow{2}{*}{17,895} & \multirow{2}{*}{\cmark} & \multirow{2}{*}{\cmark} & \multirow{2}{*}{\cmark} & \multirow{2}{*}{\cmark} & \multirow{2}{*}{\cmark} \\

& ICEWS & 4,192,212 & & & & & & \\
		\bottomrule
	\end{tabular}
\end{table}

\begin{table}[t]
\caption{Main experiment results on the MTKGA datasets. H@$k$ denotes Hits@$k$. \textbf{Bold} on dark orange: best; light orange: runner-up; \underline{underline}: best baseline in each group. \llmon/\llmoff: with/without LLMs; \timeon/\timeoff: time-aware/static. ``-'': not applicable, because the method returns a single match (H@10 and MRR). $^\star$: baselines using the same retrieved candidates. Rel.\ impr.: relative improvement over the strongest baseline. These marks apply to all tables.}
\label{tb:main results}
\centering
\scriptsize
\setlength{\tabcolsep}{3.4pt}
\begin{adjustbox}{max width=\linewidth}
\begin{tabular}{lcccccc}
\toprule
\hd &\multicolumn{3}{c}{\textbf{\wildicewswiki}} &\multicolumn{3}{c}{\textbf{\wildicewsyago}}\cr
\noalign{{\color{headc}\hrule height 3pt}\vskip -3pt}\cmidrule(lr){2-4}\cmidrule(lr){5-7}
\hd\multirow{-2}{*}{\textbf{Method}} &H@1$\uparrow$ &H@10$\uparrow$ &MRR$\uparrow$ &H@1$\uparrow$ &H@10$\uparrow$ &MRR$\uparrow$\cr
\midrule
        \grouprow{7}{Uni-modal Static KGA Methods} \cr

        \midrule
        \caps{\llmoff}{\timeoff}\MTransE
        & 0.015\sd{.004} & 0.155\sd{.021} & 0.061\sd{.006} & 0.008\sd{.003} & 0.081\sd{.014} & 0.032\sd{.004} \cr

        \addlinespace[1.5pt]
        \caps{\llmoff}{\timeoff}\AlignE
        & 0.054\sd{.013} & 0.261\sd{.022} & 0.119\sd{.009} & 0.010\sd{.002} & 0.112\sd{.019} & 0.046\sd{.008} \cr

        \caps{\llmoff}{\timeoff}\BootEA
        & 0.053\sd{.019} & 0.261\sd{.034} & 0.123\sd{.017} & 0.009\sd{.004} & 0.099\sd{.026} & 0.046\sd{.009} \cr

        \caps{\llmoff}{\timeoff}\GCNAlign
        & 0.043\sd{.008} & 0.183\sd{.014} & 0.086\sd{.007} & 0.016\sd{.005} & 0.075\sd{.009} & 0.037\sd{.004} \cr

        \caps{\llmoff}{\timeoff}\DualAMN\textit{(basic)}
        & 0.065\sd{.014} & 0.282\sd{.011} & 0.130\sd{.015} & 0.012\sd{.003} & 0.134\sd{.021} & 0.063\sd{.007} \cr

        \caps{\llmoff}{\timeoff}\DualAMN\textit{(semi-supervised)}
        & 0.026\sd{.007} & 0.175\sd{.032} & 0.084\sd{.018} & 0.015\sd{.006} & 0.080\sd{.019} & 0.036\sd{.008} \cr

        \addlinespace[1.5pt]
        \caps{\llmoff}{\timeoff}\RDGCN
        & 0.050\sd{.009} & 0.191\sd{.017} & 0.088\sd{.008} & 0.016\sd{.003} & 0.079\sd{.015} & 0.035\sd{.007} \cr

        \caps{\llmoff}{\timeoff}\DualAMN\textit{(name)}
        & 0.078\sd{.011} & 0.289\sd{.019} & 0.142\sd{.009} & 0.024\sd{.005} & 0.146\sd{.013} & 0.068\sd{.007} \cr

        \caps{\llmoff}{\timeoff}\BERT
        & 0.341\sd{.017} & 0.503\sd{.012} & 0.402\sd{.019} & 0.360\sd{.011} & 0.512\sd{.020} & 0.418\sd{.012} \cr

        \caps{\llmoff}{\timeoff}\FuAlign
        & 0.252\sd{.025} & 0.466\sd{.019} & 0.329\sd{.027} & 0.299\sd{.016} & 0.571\sd{.029} & 0.394\sd{.018} \cr

        \caps{\llmoff}{\timeoff}\BERTINT
        & 0.424\sd{.014} & \gbest{0.538}\sd{.021} & \gbest{0.465}\sd{.011} & 0.373\sd{.018} & \gbest{0.572}\sd{.014} & \gbest{0.448}\sd{.020} \cr

        \caps{\llmoff}{\timeoff}\PARIS
        & 0.431\sd{.003} & \na & \na & 0.513\sd{.004} & \na & \na \cr

        \caps{\llmon}{\timeoff}\nativerag{}$^{\star}$
        & \gbest{0.449}\sd{.031} & \na & \na & \gbest{0.531}\sd{.022} & \na & \na \cr
        \midrule

        \grouprow{7}{Uni-modal Temporal KGA Methods} \cr

        \midrule

        \caps{\llmoff}{\timeon}\TEAGNN
        & 0.043\sd{.008} & 0.240\sd{.019} & 0.108\sd{.007} & 0.014\sd{.003} & 0.104\sd{.016} & 0.047\sd{.008} \cr

        \caps{\llmoff}{\timeon}\TREA
        & 0.070\sd{.013} & 0.270\sd{.016} & 0.129\sd{.011} & 0.019\sd{.005} & 0.138\sd{.021} & 0.058\sd{.007} \cr

        \caps{\llmoff}{\timeon}\STEA
        & 0.072\sd{.009} & 0.249\sd{.023} & 0.126\sd{.012} & 0.019\sd{.004} & 0.119\sd{.013} & 0.051\sd{.006} \cr

        \caps{\llmoff}{\timeon}\Dualmatch
        & 0.035\sd{.006} & 0.200\sd{.017} & 0.091\sd{.008} & 0.018\sd{.004} & 0.111\sd{.018} & 0.049\sd{.007} \cr

        \caps{\llmoff}{\timeon}\SimpleHHEA
        & 0.509\sd{.018} & 0.641\sd{.013} & 0.558\sd{.020} & 0.517\sd{.021} & 0.675\sd{.017} & 0.576\sd{.014} \cr

        \caps{\llmoff}{\timeon}\SimpleHHEA\textit{(structure)}
        & 0.514\sd{.013} & 0.640\sd{.020} & 0.562\sd{.014} & 0.534\sd{.012} & 0.648\sd{.019} & 0.574\sd{.011} \cr

        \caps{\llmoff}{\timeon}\MGTEA
        & 0.421\sd{.019} & 0.526\sd{.015} & 0.459\sd{.013} & 0.417\sd{.014} & 0.516\sd{.022} & 0.452\sd{.016} \cr

        \caps{\llmon}{\timeon}\QUARTER
        & 0.548\sd{.016} & 0.659\sd{.022} & 0.587\sd{.014} & 0.554\sd{.020} & 0.686\sd{.017} & 0.601\sd{.023} \cr

        \caps{\llmon}{\timeon}\EasyEA
        & 0.569\sd{.023} & 0.668\sd{.018} & 0.605\sd{.025} & 0.588\sd{.019} & 0.715\sd{.026} & 0.636\sd{.017} \cr

        \caps{\llmon}{\timeon}\ChatEA
        & 0.581\sd{.026} & 0.674\sd{.019} & 0.614\sd{.021} & \second{\gbest{0.612}}\sd{.018} & 0.724\sd{.028} & 0.654\sd{.020} \cr

        \caps{\llmon}{\timeon}\adacoagentea\textit{(supervised)}
        & \second{\gbest{0.617}}\sd{.029} & \second{\gbest{0.728}}\sd{.018} & \second{\gbest{0.656}}\sd{.022} & 0.610\sd{.027} & \second{\gbest{0.782}}\sd{.033} & \second{\gbest{0.669}}\sd{.021} \cr

        \caps{\llmon}{\timeon}\self{}$^{\star}$
        & 0.354\sd{.043} & \na & \na & 0.402\sd{.036} & \na & \na \cr

        \caps{\llmon}{\timeon}\selfrag{}$^{\star}$
        & 0.461\sd{.031} & \na & \na & 0.576\sd{.034} & \na & \na \cr

        \midrule

        \grouprow{7}{Multi-modal Static KGA Methods} \cr

        \midrule

        \caps{\llmoff}{\timeoff}\EVA
        & 0.443\sd{.022} & 0.546\sd{.017} & 0.478\sd{.024} & 0.391\sd{.015} & 0.471\sd{.026} & 0.419\sd{.018} \cr

        \caps{\llmoff}{\timeoff}\MEAformer
        & 0.534\sd{.019} & 0.621\sd{.030} & 0.565\sd{.021} & 0.503\sd{.025} & 0.657\sd{.018} & 0.558\sd{.023} \cr

        \caps{\llmoff}{\timeoff}\DESAlign
        & 0.561\sd{.021} & 0.655\sd{.015} & 0.594\sd{.014} & 0.583\sd{.014} & 0.682\sd{.024} & 0.618\sd{.017} \cr

        \caps{\llmoff}{\timeoff}\IBMEA
        & 0.582\sd{.014} & 0.678\sd{.020} & 0.615\sd{.012} & 0.601\sd{.018} & 0.704\sd{.014} & 0.635\sd{.020} \cr

        \caps{\llmoff}{\timeoff}\CDMEA
        & 0.595\sd{.017} & 0.690\sd{.012} & 0.628\sd{.019} & 0.608\sd{.014} & 0.718\sd{.021} & 0.646\sd{.013} \cr

        \caps{\llmoff}{\timeoff}\HUMEA
        & 0.576\sd{.016} & 0.684\sd{.023} & 0.611\sd{.014} & 0.589\sd{.019} & 0.708\sd{.015} & 0.629\sd{.012} \cr

        \caps{\llmoff}{\timeoff}\rmmea
        & \gbest{0.612}\sd{.011} & \gbest{0.715}\sd{.017} & \gbest{0.648}\sd{.012} & \gbest{0.611}\sd{.016} & \gbest{0.733}\sd{.012} & \gbest{0.652}\sd{.015} \cr

        \caps{\llmoff}{\timeoff}\RULE
        & 0.602\sd{.015} & 0.709\sd{.012} & 0.638\sd{.017} & 0.605\sd{.011} & 0.726\sd{.019} & 0.644\sd{.013} \cr

        \caps{\llmon}{\timeoff}\MMChatAlign
        & 0.587\sd{.024} & 0.693\sd{.019} & 0.624\sd{.021} & 0.579\sd{.025} & 0.701\sd{.022} & 0.620\sd{.027} \cr

        \caps{\llmon}{\timeoff}\LGEA
        & 0.606\sd{.021} & 0.712\sd{.026} & 0.642\sd{.018} & 0.596\sd{.023} & 0.721\sd{.017} & 0.638\sd{.020} \cr

        \caps{\llmon}{\timeoff}\mmkgcot{}$^{\star}$
        & 0.483\sd{.039} & \na & \na & 0.512\sd{.033} & \na & \na \cr

        \caps{\llmon}{\timeoff}\mmkgrag{}$^{\star}$
        & 0.537\sd{.025} & \na & \na & 0.573\sd{.029} & \na & \na \cr
        \midrule
        \grouprow{7}{Multi-modal Temporal KGA Methods} \cr
        \midrule
        \caps{\llmoff}{\timeon}\DynEA
        & \gbest{0.527}\sd{.018} & \gbest{0.634}\sd{.022} & \gbest{0.563}\sd{.016} & \gbest{0.509}\sd{.015} & \gbest{0.642}\sd{.020} & \gbest{0.554}\sd{.014} \cr
        \addlinespace[1.5pt]
        \midrule
		\ours\caps{\llmon}{\timeon}\textbf{\our (Ours)}
        & \best{0.818}\sd{.009} & \best{0.871}\sd{.005} & \best{0.836}\sd{.006} & \best{0.816}\sd{.011} & \best{0.889}\sd{.006} & \best{0.842}\sd{.008}\cr
        \midrule
\textit{Rel.\ impr.\ (\%)}
& \impr{+32.6} & \impr{+19.6} & \impr{+27.4}
& \impr{+33.3} & \impr{+13.7} & \impr{+25.9} \cr
        \bottomrule
\end{tabular}
\end{adjustbox}
\end{table}

\section{Experiments}\label{sec:exp}
In this section, we empirically evaluate the proposed datasets and framework from various perspectives to address the following research questions (RQs):

\squishlist
\item \textbf{RQ1: Can \our address the challenges of MTKGA and outperform existing baselines?} (Sec.~\ref{sec4:main_experiment})

\item \textbf{RQ2: Is MTKGA a challenging task, and what insights do the proposed benchmarks provide?} (Sec.~\ref{sec4:main_experiment})

\item \textbf{RQ3: How does each architectural component and each input modality contribute to \our?} (Sec.~\ref{sec4:ablation})

\item \textbf{RQ4: Do the gains of \our come from the LLM's parametric knowledge or from its framework?} (Sec.~\ref{sec4:leakage})

\item \textbf{RQ5: Does \our balance alignment accuracy and efficiency in MTKGA?} (Sec.~\ref{sec4:efficiency})

\item \textbf{RQ6: How well does \our generalize across foundation models and further scenarios?} (Sec.~\ref{sec4:generality})

\squishend

\subsection{Experimental Setting}\label{sec4:set}

\subsubsection{Benchmark Datasets} To address the lack of benchmarks for MTKGA, we construct two new benchmark datasets, \wildicewswiki and \wildicewsyago. Following established guidelines~\cite{simplehhea,sun20}, we bridge the domain-specific \textit{ICEWS} (political events, 1995--2021) with general-purpose KGs (\textit{Wikidata} and \textit{YAGO}). Unlike existing benchmarks that assume static or synchronized modalities, these datasets preserve the asynchronous evolution of evidence (e.g., timestamped news images, audio, videos, and text appearing days after an event). In addition, we employ iterative degree-based sampling~\cite{sun20} to ensure realistic topological distributions. To verify generalization, we also evaluate on the established multi-modal static benchmark \fbdb~\cite{mmkg19,meaformer}, and Tab.~\ref{tab:stats} summarizes the statistics of all datasets.

\subsubsection{Benchmark Configurations}
We compare \our with 37 representative baseline methods from four related categories. To ensure a fair comparison in the MTKGA setting, we adapt baselines that are not multi-modal or not temporal by flattening available evidence into unified feature representations where applicable. Because no baseline processes all four raw attribute modalities (image, text, audio, and video), for modalities unsupported by a given baseline architecture, we convert the signals into a shared textual semantic space via Qwen3-Omni-30B-A3B-Instruct before feeding them into baseline methods, while baselines that natively support visual inputs directly receive the raw images. This preprocessing ensures consistent multi-modal perceptual quality across configurations, so that performance differences reflect alignment design rather than modality access. 1) \textbf{Uni-modal Static KGA:} We include 11 methods, namely \MTransE~\cite{MTransE}, \AlignE~\cite{BootEA}, \BootEA~\cite{BootEA}, \GCNAlign~\cite{GCN-Align}, \RDGCN~\cite{RDGCN}, \DualAMN~\cite{Dual-AMN}, \BERT~\cite{bert}, \FuAlign~\cite{Fualign}, \BERTINT~\cite{BERT-INT}, \PARIS~\cite{PARIS,vldbea02}, and \nativerag~\cite{ragwww25,adacoagentea,hydra25}. 2) \textbf{Uni-modal Temporal KGA:} We include 12 methods, namely \TEAGNN~\cite{TEA-GNN}, \TREA~\cite{TREA}, \STEA~\cite{STEA}, \Dualmatch~\cite{dualmatch}, \SimpleHHEA~\cite{simplehhea}, \ChatEA~\cite{chatea}, \MGTEA~\cite{Zeng2024BenchmarkF}, \adacoagentea~\cite{adacoagentea}, \QUARTER~\cite{quarter}, \EasyEA~\cite{easyea}, \self~\cite{selfcot,adacoagentea,hydra25}, and \selfrag~\cite{selfrag,adacoagentea,hydra25}. 3) \textbf{Multi-modal Static KGA:} We include 13 methods, namely \EVA~\cite{EVA}, \mmea~\cite{MMEA}, \MEAformer~\cite{meaformer}, \DESAlign~\cite{DESAlign}, \IBMEA~\cite{IBMEA}, \CDMEA~\cite{sigir25mmea}, \HUMEA~\cite{humea}, \rmmea~\cite{guoaaai26}, \RULE~\cite{rule26}, \MMChatAlign~\cite{mmchatalign}, \LGEA~\cite{lgea}, \mmkgcot~\cite{cot2022}, and \mmkgrag~\cite{ragwww25}. 4) \textbf{Multi-modal Temporal KGA:} We include \DynEA~\cite{zhou2025entity}, an early method designed for MTKGs, which fuses entity names, images, timestamps, and relational structure through contrastive attention, with fusion weights shared by all entities. Methods with several variants (e.g., \DualAMN) are reported per variant.

\subsubsection{Evaluation Protocol} To evaluate the alignment quality of \our and the baselines, we follow established conventions~\cite{tois21,sun20,simplehhea}, rank the target entities for each source entity, and use Hits@1, Hits@10, and Mean Reciprocal Rank (MRR) as evaluation metrics. For models that provide only final alignment results, such as \PARIS, Hits@1 is replaced with precision, and Hits@10 and MRR are not applicable. Additionally, we use runtime (in seconds) as an efficiency metric. For the main results in Tab.~\ref{tb:main results}, we repeat
each experiment 5 times with different random seeds and report the mean and standard deviation. All baselines are reproduced with their official code under the same settings, and LLM-based baselines use the same LLM setting as \our.

\subsection{Main Experiment Results (RQ1 \& RQ2)}\label{sec4:main_experiment}

\subsubsection{Comparison with Baselines (RQ1)} Tab.~\ref{tb:main results} compares \our with the baseline methods on the two MTKGA datasets. \our achieves the best results on all metrics, with up to 33.3\% relative Hits@1 improvement over the strongest baseline. Key observations are as follows:

\begin{itemize}[leftmargin=*] \item \textbf{Comparison with Specialized Baselines:} \our surpasses all four categories of specialized baselines, namely (1) \textit{Uni-modal Static} (e.g., \nativerag), (2) \textit{Uni-modal Temporal} (e.g., \adacoagentea), (3) \textit{Multi-modal Static} (e.g., \mmkgrag, \rmmea), and (4) \textit{Multi-modal Temporal} (\DynEA). On the MTKGA datasets, \our achieves up to 82.2\%, 33.3\%, 33.7\%, and 60.3\% relative Hits@1 improvements over the strongest baselines of these four categories, respectively. This shows that modeling temporal dynamics or multi-modal features in isolation is insufficient for MTKGA, and even \DynEA, which fuses modalities with weights shared by all entities, cannot cope with asynchronously evolving evidence. \item \textbf{Advantage over LLM-based Reasoning:} Compared to LLM-centric methods (including CoT-, RAG-, and agent-based methods), \our consistently yields better results. This shows that formulating MTKGA as a selective decision problem over a conditional projection space yields more effective reasoning than general-purpose LLM prompting. \end{itemize}

\subsubsection{Task Value and Dataset Challenge (RQ2)} The results on \wildicewswiki and \wildicewsyago reveal the challenges of MTKGA. As shown in Tab.~\ref{tb:main results}, the strongest baselines reach Hits@1 scores of only 0.617 and 0.612 on \wildicewswiki and \wildicewsyago, respectively, so uni-modal static, uni-modal temporal, and multi-modal static KGA methods all struggle with \emph{temporally evolving evidence streams}. The wide gap between these baselines and \our (0.818 and 0.816) shows the difficulty of MTKGA and the value of modeling temporal evidence evolution.

\begin{figure}[t]
    \small
    \centering
    \includegraphics[width=1\linewidth]{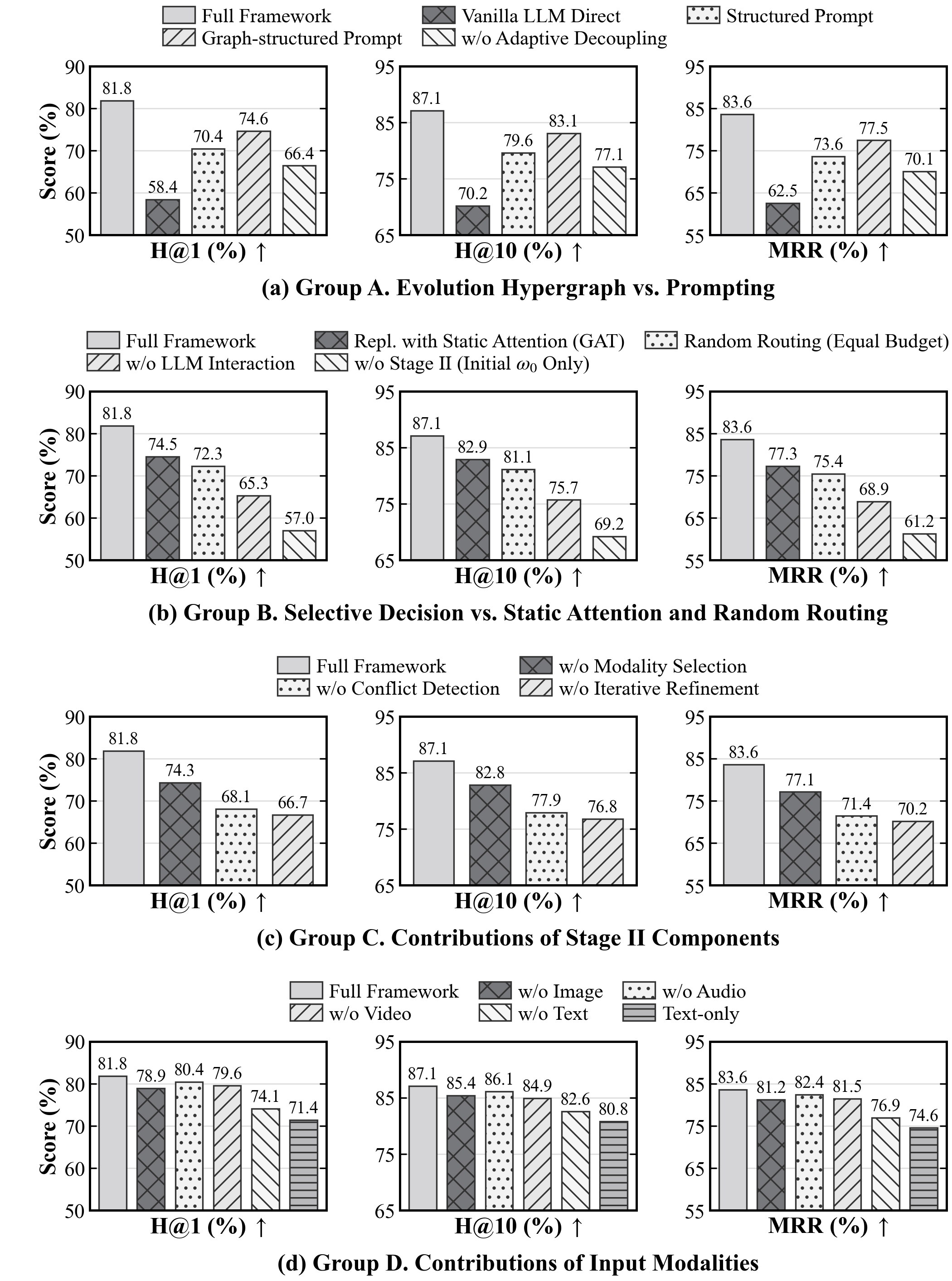}
    \caption{Ablation study on \wildicewswiki. Panels (a)--(d) correspond to Groups~A--D in Sec.~\ref{sec4:ablation}.}
    \label{fig:ablation}
\end{figure}

\subsection{Ablation Study (RQ3)}\label{sec4:ablation}

Fig.~\ref{fig:ablation} reports four groups of ablations, each isolating one source of the gains of \our. Group~A tests whether the evolution hypergraph of Stage~I contributes beyond prompt formatting, Group~B tests whether the uncertainty-driven decision of Stage~II is needed beyond static modality weighting, LLM-free refinement, and random LLM routing, Group~C removes the individual components of Stage~II, and Group~D removes one input modality at a time. All variants use the same top-$k$ candidates as \our.

\subsubsection{Evolution Hypergraph vs. Prompting}
A natural question is whether the evolution hypergraph adds structural value or merely serves as a prompt wrapper. To investigate this, we compare against three prompt-based variants, namely (1) \textbf{Vanilla LLM Direct}, which feeds the linearized raw facts to the LLM, (2) \textbf{Structured Prompt}, which organizes the same facts in a strict time-grouped schema, and (3) \textbf{Graph-structured Prompt}, which linearizes hyperedge relations into natural language (e.g., ``entity A is connected to entity B via modality $m$ at time $\tau$'') without imposing hyperedge constraints or symbolic temporal boundaries.
Results in Group A show a consistent progression from Vanilla LLM Direct ($0.584$) through Structured Prompt ($0.704$) and Graph-structured Prompt ($0.746$) to \our ($0.818$). Text formatting accounts for 12.0 points of gain, linearized relational context adds 4.2 points, and the layered symbolic constraints of the evolution hypergraph contribute the remaining 7.2 points, so the gains of \our are not merely due to clearer data presentation. Moreover, removing adaptive decoupling causes an 18.8\% drop, showing that separating evidence by period and modality prevents noise propagation.

\subsubsection{Selective Decision vs. Static and Random Routing}
In MTKGA settings, the reliability of evidence fluctuates over time (e.g., visual features may be informative at $\tau_1$ but missing or noisy at $\tau_2$).
To test whether this dynamic uncertainty requires selective decision, we replace Stage~II with a \textbf{Static Attention Mechanism} (Group B), a graph attention network that fuses the modalities with fixed learned weights. While static attention outperforms the Stage~I weights alone without Stage~II (0.745 vs. 0.570), it still lags behind \our by 8.9\%.
This gap indicates that fixed weights cannot adapt to instance-level evidence fluctuations, which \our handles by routing uncertain entities to the LLM and refining the weights at every iteration.
Two further variants separate the value of uncertainty-driven routing from that of LLM capacity and structural refinement. \textbf{\textit{w/o} LLM Interaction} disables $\mathcal{R}_{\mathrm{LLM}}$ ($\mathcal{D}_\ell = \emptyset$) while retaining Stage~I, pseudo-anchors, and temporal-structural refinement. It improves over the Stage~I weights alone (0.653 vs.\ 0.570), so the evolution hypergraph and the structural encoder already provide a strong signal without the LLM, yet it trails \our by 20.2\%, which quantifies the gain of cross-modal temporal reasoning. \textbf{Random Routing} replaces $\mathcal{D}_\ell$ with a uniformly random subset of the same size at each iteration and keeps all other components unchanged. Under this equal LLM budget of 0.391 calls per entity, it reaches only 0.723 Hits@1, 11.6\% below \our, showing that directing LLM calls to uncertain entities is far more effective than spending the same budget uniformly.

\subsubsection{Contributions of Stage II Components}
Group C examines the components of the selective decision. Removing uncertainty-guided modality selection reduces Hits@1 by 9.2\%, and removing cross-modal conflict detection causes a 16.7\% drop because the LLM then also revises entities whose layers already agree and can override consistent cross-modal evidence, showing that \our benefits from identifying \emph{where} to reason rather than processing all evidence uniformly. Removing iterative refinement results in an 18.5\% decrease, showing that the feedback from pseudo-anchors and temporal-structural similarities is important when the initial evidence is ambiguous.

\subsubsection{Contributions of Input Modalities}
Group D quantifies the independent contribution of each input modality by removing one modality stream at a time while retaining all architectural components. Text removal produces the largest relative decline in Hits@1 (9.4\%), reflecting its role as the primary semantic signal in the evolution hypergraph. Among the non-textual modalities, removing images causes the largest decline (3.5\%), followed by video (2.7\%) and audio (1.7\%). The Text-only variant loses 12.7\%, more than the 7.9\% lost in total by removing image, audio, and video individually, indicating positive cross-modal synergy. Image, audio, and video observations supply corroborating evidence that reduces alignment entropy for entities whose textual descriptions are sparse or temporally inconsistent.

\subsection{Parametric Knowledge vs. Framework (RQ4)}\label{sec4:leakage}
Since our benchmarks are derived from ICEWS, Wikidata, and YAGO, which are well covered in the pre-training data of LLMs, we test whether the gains of \our stem from \emph{parametric knowledge leakage}, i.e., the LLM recalling memorized entity identities rather than reasoning over the hypergraph evidence.

\begin{table*}[t]
\centering
\scriptsize
\caption{Parametric knowledge probes (top), \our with eight foundation model backbones (middle), and text-masked controls (bottom) on \wildicewswiki and \wildicewsyago. Relative improvements ($\uparrow$\%) are computed against Zero-shot GPT-5.2 (name only), and $\dagger$ marks the default backbone.}
\setlength{\tabcolsep}{4pt}
\begin{adjustbox}{max width=\textwidth}
\begin{tabular}{l ccc ccc}
\toprule
\hd &
\multicolumn{3}{c}{\textbf{\wildicewswiki}} &
\multicolumn{3}{c}{\textbf{\wildicewsyago}} \\
\noalign{{\color{headc}\hrule height 3pt}\vskip -3pt}\cmidrule(lr){2-4} \cmidrule(lr){5-7}
\hd\multirow{-2}{*}{\textbf{Method}} & H@1$\uparrow$ & H@10$\uparrow$ & MRR$\uparrow$ & H@1$\uparrow$ & H@10$\uparrow$ & MRR$\uparrow$ \\
\midrule
\grouprow{7}{Parametric Knowledge Probes (ranking $\mathcal{C}_k(e^s)$ without hypergraph context)} \\
\midrule
\textsf{Zero-shot Qwen3-Omni-30B-A3B} (name only)
& 0.317 & 0.462 & 0.371
& 0.289 & 0.441 & 0.346 \\
\textsf{Zero-shot Qwen3-Omni-30B-A3B} (name + description)
& 0.483 & 0.591 & 0.524
& 0.458 & 0.582 & 0.504 \\
\textsf{Zero-shot GPT-5.2} (name only)
& 0.352 & 0.493 & 0.408
& 0.329 & 0.476 & 0.384 \\
\textsf{Zero-shot GPT-5.2} (name + description)
& 0.514 & 0.619 & 0.556
& 0.491 & 0.608 & 0.535 \\
\midrule
\grouprow{7}{\our with Various Foundation Model Backbones} \\
\midrule
\our \textit{w/} Qwen2.5-72B-Instruct
& 0.734$_{\textcolor{imprc}{\uparrow108.5\%}}$ & 0.831$_{\textcolor{imprc}{\uparrow68.6\%}}$ & 0.772$_{\textcolor{imprc}{\uparrow89.2\%}}$
& 0.742$_{\textcolor{imprc}{\uparrow125.5\%}}$ & 0.824$_{\textcolor{imprc}{\uparrow73.1\%}}$ & 0.774$_{\textcolor{imprc}{\uparrow101.6\%}}$ \\
\our \textit{w/} Llama3-70B-Instruct
& 0.771$_{\textcolor{imprc}{\uparrow119.0\%}}$ & 0.856$_{\textcolor{imprc}{\uparrow73.6\%}}$ & 0.803$_{\textcolor{imprc}{\uparrow96.8\%}}$
& 0.779$_{\textcolor{imprc}{\uparrow136.8\%}}$ & 0.863$_{\textcolor{imprc}{\uparrow81.3\%}}$ & 0.811$_{\textcolor{imprc}{\uparrow111.2\%}}$ \\
\our \textit{w/} GPT-5-mini
& 0.786$_{\textcolor{imprc}{\uparrow123.3\%}}$ & 0.867$_{\textcolor{imprc}{\uparrow75.9\%}}$ & 0.815$_{\textcolor{imprc}{\uparrow99.8\%}}$
& 0.791$_{\textcolor{imprc}{\uparrow140.4\%}}$ & 0.859$_{\textcolor{imprc}{\uparrow80.5\%}}$ & 0.817$_{\textcolor{imprc}{\uparrow112.8\%}}$ \\
\our \textit{w/} DeepSeek-V3
& 0.798$_{\textcolor{imprc}{\uparrow126.7\%}}$ & 0.863$_{\textcolor{imprc}{\uparrow75.1\%}}$ & 0.823$_{\textcolor{imprc}{\uparrow101.7\%}}$
& 0.804$_{\textcolor{imprc}{\uparrow144.4\%}}$ & 0.871$_{\textcolor{imprc}{\uparrow83.0\%}}$ & 0.829$_{\textcolor{imprc}{\uparrow115.9\%}}$ \\
\our \textit{w/} DeepSeek-R1
& 0.811$_{\textcolor{imprc}{\uparrow130.4\%}}$ & 0.866$_{\textcolor{imprc}{\uparrow75.7\%}}$ & 0.831$_{\textcolor{imprc}{\uparrow103.7\%}}$
& 0.819$_{\textcolor{imprc}{\uparrow148.9\%}}$ & 0.884$_{\textcolor{imprc}{\uparrow85.7\%}}$ & 0.844$_{\textcolor{imprc}{\uparrow119.8\%}}$ \\
\ours\our \textit{w/} Qwen3-Omni-30B-A3B$^\dagger$
& 0.818$_{\textcolor{imprc}{\uparrow132.4\%}}$ & \second{0.871}$_{\textcolor{imprc}{\uparrow76.7\%}}$ & 0.836$_{\textcolor{imprc}{\uparrow104.9\%}}$
& 0.816$_{\textcolor{imprc}{\uparrow148.0\%}}$ & 0.889$_{\textcolor{imprc}{\uparrow86.8\%}}$ & 0.842$_{\textcolor{imprc}{\uparrow119.3\%}}$ \\
\our \textit{w/} GPT-5.2
& \second{0.823}$_{\textcolor{imprc}{\uparrow133.8\%}}$ & 0.868$_{\textcolor{imprc}{\uparrow76.1\%}}$ & \second{0.839}$_{\textcolor{imprc}{\uparrow105.6\%}}$
& \best{0.833}$_{\textcolor{imprc}{\uparrow153.2\%}}$ & \second{0.892}$_{\textcolor{imprc}{\uparrow87.4\%}}$ & \second{0.855}$_{\textcolor{imprc}{\uparrow122.7\%}}$ \\
\our \textit{w/} Claude Sonnet 4.6
& \best{0.831}$_{\textcolor{imprc}{\uparrow136.1\%}}$ & \best{0.876}$_{\textcolor{imprc}{\uparrow77.7\%}}$ & \best{0.847}$_{\textcolor{imprc}{\uparrow107.6\%}}$
& \second{0.829}$_{\textcolor{imprc}{\uparrow152.0\%}}$ & \best{0.901}$_{\textcolor{imprc}{\uparrow89.3\%}}$ & \best{0.858}$_{\textcolor{imprc}{\uparrow123.4\%}}$ \\
\midrule
\grouprow{7}{Text Masking (entity text replaced by \texttt{[MASK]} in both MTKGs and prompts)} \\
\midrule
\textsf{Zero-shot Qwen3-Omni-30B-A3B} (text-masked)
& 0.189 & 0.344 & 0.246
& 0.176 & 0.318 & 0.229 \\
\textsf{Zero-shot GPT-5.2} (text-masked)
& 0.223 & 0.361 & 0.275
& 0.208 & 0.354 & 0.261 \\
\our \textit{w/} Qwen3-Omni-30B-A3B (text-masked)
& 0.728 & 0.807 & 0.757
& 0.719 & 0.819 & 0.755 \\
\our \textit{w/} GPT-5.2 (text-masked)
& 0.736 & 0.814 & 0.764
& 0.741 & 0.826 & 0.773 \\
\bottomrule
\end{tabular}
\end{adjustbox}
\label{tab:leakage}
\end{table*}

To this end, we construct zero-shot probes with the default Qwen3-Omni-30B-A3B and with GPT-5.2 that strip away all framework context.
The \textbf{name only} probe gives the LLM solely the source and target entity names and asks it to rank the candidates $\mathcal{C}_k(e^s)$ without any temporal, structural, or multi-modal input, which provides the minimum possible contextual scaffold.
The \textbf{name + description} probe additionally supplies each entity's textual description, providing the maximum surface-level context obtainable from parametric recall alone without invoking the hypergraph pipeline.
To disentangle the framework contribution from backbone capacity, the middle block of Tab.~\ref{tab:leakage} evaluates \our across eight backbones of varying capability, from Qwen2.5-72B-Instruct to Claude Sonnet 4.6. The bottom block masks all entity text in MTKGs and prompts on the same candidate sets, removing cues for recalling memorized identities.

As shown in Tab.~\ref{tab:leakage}, the name-only probes reach Hits@1 of at most 0.352 on \wildicewswiki and 0.329 on \wildicewsyago, serving as a reference for direct parametric recall on this task.
Adding textual descriptions raises the stronger GPT-5.2 probe to 0.514 and 0.491, which still remain 30.4 and 32.5 Hits@1 points below \our with the default Qwen3-Omni-30B-A3B backbone, showing that surface-level entity descriptions cannot substitute for structured temporal-modal reasoning.
Across all eight backbones, \our outperforms all zero-shot probes. With the same GPT-5.2 backbone, \our raises Hits@1 from 0.514 to 0.823 on \wildicewswiki and from 0.491 to 0.833 on \wildicewsyago, and even the weakest backbone, Qwen2.5-72B-Instruct (Hits@1 of 0.734 and 0.742), exceeds the strongest probe by 22.0 and 25.1 points.
When entity text is masked, the probes fall to at most 0.223 and 0.208, whereas \our with Qwen3-Omni-30B-A3B retains 0.728 and 0.719, i.e., 89.0\% and 88.1\% of its full-text Hits@1, because its evidence comes from the time-aligned multi-modal observations rather than from recalled identities.
Moreover, the Vanilla LLM Direct variant in Fig.~\ref{fig:ablation}, which receives the same candidates and observations without the evolution hypergraph, reaches only 0.584 Hits@1, so the gain of \our cannot be explained by the parametric knowledge of its backbone.
These results collectively demonstrate that the main gains of \our derive from its framework design rather than from memorized entity knowledge.

\subsection{Efficiency Analysis (RQ5)}\label{sec4:efficiency}
To address \textbf{RQ5}, we evaluate \our in terms of computational efficiency (runtime) and economic cost (token consumption) against two groups of representative baselines, namely (i) LLM-based baselines (e.g., \ChatEA, \selfrag, \adacoagentea, and \mmkgrag), which exploit LLMs but incur high computational overhead, and (ii) the lightweight baseline \SimpleHHEA\textit{(structure)}, which is efficient but less accurate. We further examine the convergence of the selective decision loop, its sensitivity to the iteration cap, and its scalability to larger MTKGs.

\subsubsection{Cost Comparison}

\begin{table}[t]
\centering
\scriptsize
\caption{Efficiency of \our and representative baselines on \wildicewswiki. Tokens and time are averaged per test source entity.}
\adjustbox{max width=\linewidth}{
\begin{tabular}{lccccc}
    \toprule
    \hd &\multicolumn{3}{c}{\textbf{Effectiveness}} &\multicolumn{2}{c}{\textbf{Cost}}\cr
    \noalign{{\color{headc}\hrule height 3pt}\vskip -3pt}\cmidrule(lr){2-4}\cmidrule(lr){5-6}
\hd\multirow{-2}{*}{\textbf{Method}} & H@1$\uparrow$ & H@10$\uparrow$ & MRR$\uparrow$ & Avg.\ tokens$\downarrow$ & Avg.\ time (s)$\downarrow$\cr
    \midrule

    \ChatEA & 0.581 & 0.674 & 0.614 & 44,693 & 76.3\cr

    \selfrag{}$^{\star}$ & 0.461 & \na & \na & 23,684 & 44.5\cr

    \adacoagentea\textit{(supervised)} & \second{0.617} & \second{0.728} & \second{0.656} & \second{8,543} & 27.8\cr

    \mmkgrag{}$^\star$ & 0.537 & \na & \na & 42,727 & 57.9\cr

    \SimpleHHEA\textit{(structure)} & 0.514 & 0.640 & 0.562 & \na & \best{1.4}\cr

    \midrule
    \ours\textbf{\our (Ours)} & \best{0.818} & \best{0.871} & \best{0.836} & \best{4,351} & \second{4.1}\cr
    \bottomrule
\end{tabular}}
\label{tb: compare_cost}
\end{table}

As shown in Tab.~\ref{tb: compare_cost}, \our achieves a favorable balance between effectiveness and efficiency. Compared to \adacoagentea, \our reduces execution time by 85.3\% (4.1s vs. 27.8s) and token consumption by 49.1\%, while achieving a 32.6\% higher Hits@1. Although \our is slower than \SimpleHHEA\textit{(structure)}, it achieves 59.1\% higher Hits@1, showing that the additional cost of selective LLM reasoning over time-indexed modalities is repaid by a substantial accuracy gain.
This efficiency stems from the selective decision. Unlike RAG or agent-based methods that process every entity, \our invokes the LLM only for uncertain entities that no other modality layer corroborates, so its cost is driven by the frequency of such entities.

\subsubsection{Convergence}
Tab.~\ref{tab:convergence} reports per-iteration statistics of the selective decision loop on \wildicewswiki.
Most source entities (71.4\%) are resolved on the evolution hypergraph without any LLM call because their modality layers are confident or agree, and temporal-structural refinement still reduces their alignment entropy by 0.18 on average, further sharpening their already low initial entropy.
The remaining entities are uncertain and not corroborated across modality layers, so they are verified by the LLM. Of all source entities, 20.8\%, 5.1\%, and 2.7\% terminate after one, two, and three LLM rounds, respectively, with decreasing Hits@1 (0.762, 0.678, and 0.569) that reflects more pronounced cross-modal disagreement.
On average, each entity requires 0.391 LLM calls (Fig.~\ref{fig:lmax}), and the weighted Hits@1 equals the 0.818 of Tab.~\ref{tb:main results}.

\begin{table}[t]
\centering
\scriptsize
\caption{Per-iteration breakdown of the selective decision loop on \wildicewswiki ($L_{\max}=3$, $\delta=0.5$). Entities are grouped by the number of LLM rounds after which they terminate. $\Delta H$: average reduction of the modality-weighted alignment entropy of an entity from Stage~I to termination.}
\setlength{\tabcolsep}{4.2pt}
\adjustbox{max width=\linewidth}{
\begin{tabular}{lc ccc c}
\toprule
\hd & \textbf{No LLM} & \multicolumn{3}{c}{\textbf{LLM rounds}} & \\
\noalign{{\color{headc}\hrule height 3pt}\vskip -3pt}\cmidrule(lr){2-2}\cmidrule(lr){3-5}
\hd\multirow{-2}{*}{\textbf{Metric}} & 0 & 1 & 2 & 3 & \multirow{-2}{*}{\textbf{Overall}} \\
\midrule
Entities (\%)                  & 71.4\% & 20.8\% & 5.1\%  & 2.7\%  & 100.0\% \\
H@1$\uparrow$                  & 0.854  & 0.762  & 0.678  & 0.569  & 0.818 \\
Entropy reduction $\Delta H$   & 0.18   & 0.76   & 0.52   & 0.29   & 0.32  \\
\bottomrule
\end{tabular}}
\label{tab:convergence}
\end{table}

\subsubsection{Sensitivity to the Iteration Cap $L_{\max}$}
\begin{figure}[t]
    \small
    \centering
    \includegraphics[width=1\linewidth]{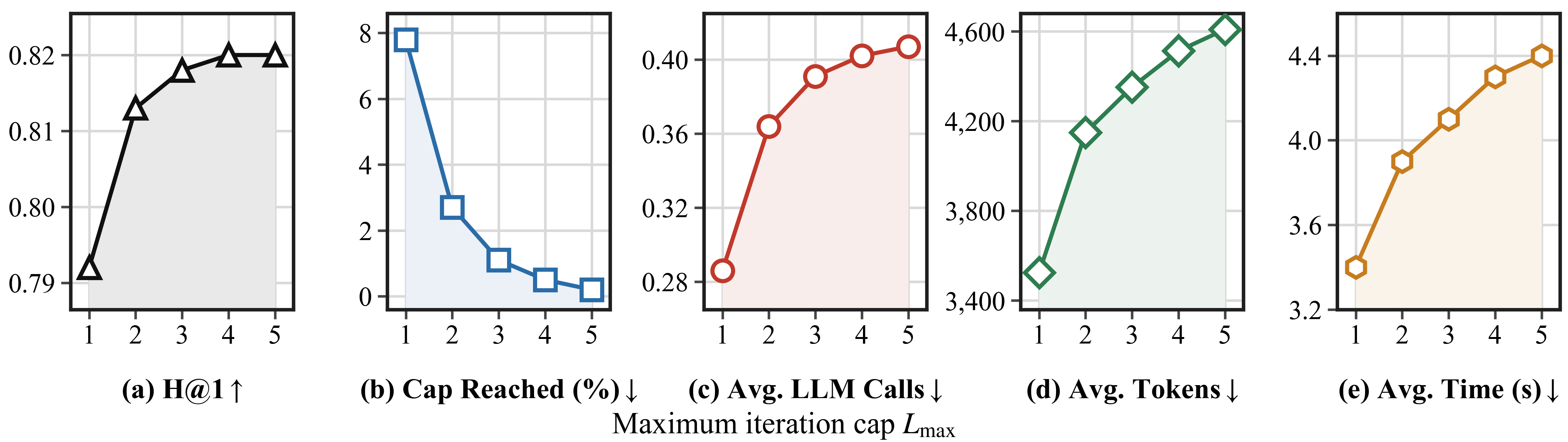}
    \caption{Sensitivity of \our to the iteration cap $L_{\max}$ on \wildicewswiki ($\delta = 0.5$). Avg.\ tokens and Avg.\ time are measured per test source entity.}
    \label{fig:lmax}
\end{figure}

To examine the effect of the iteration cap, we vary $L_{\max} \in \{1, 2, 3, 4, 5\}$ and report Hits@1, the proportion of entities reaching the cap, the average numbers of LLM calls and tokens, and the average time in Fig.~\ref{fig:lmax}.
Setting $L_{\max}=1$ yields a Hits@1 of 0.792, with 7.8\% of entities reaching the cap, indicating that one iteration is insufficient for entities with pronounced cross-modal conflict.
Increasing to $L_{\max}=2$ recovers most of the performance gap (Hits@1 of 0.813, with 2.7\% of entities reaching the cap), as the second iteration resolves the majority of remaining conflicts.
At $L_{\max}=3$, Hits@1 reaches 0.818 with only 1.1\% of entities reaching the cap, indicating that most detectable conflicts are resolved within three iterations (the 2.7\% in Tab.~\ref{tab:convergence} also includes entities that converge in the third round).
Further increasing to $L_{\max}=4$ and $L_{\max}=5$ leaves Hits@1 essentially unchanged (0.820), while token consumption grows by 3.7\% and 5.9\%, respectively, which shows diminishing returns beyond three iterations.
Taken together, these results support $L_{\max}=3$ as the operating point that balances alignment quality and cost.

\subsubsection{Scalability}
\begin{figure}[t]
    \small
    \centering
    \includegraphics[width=1\linewidth]{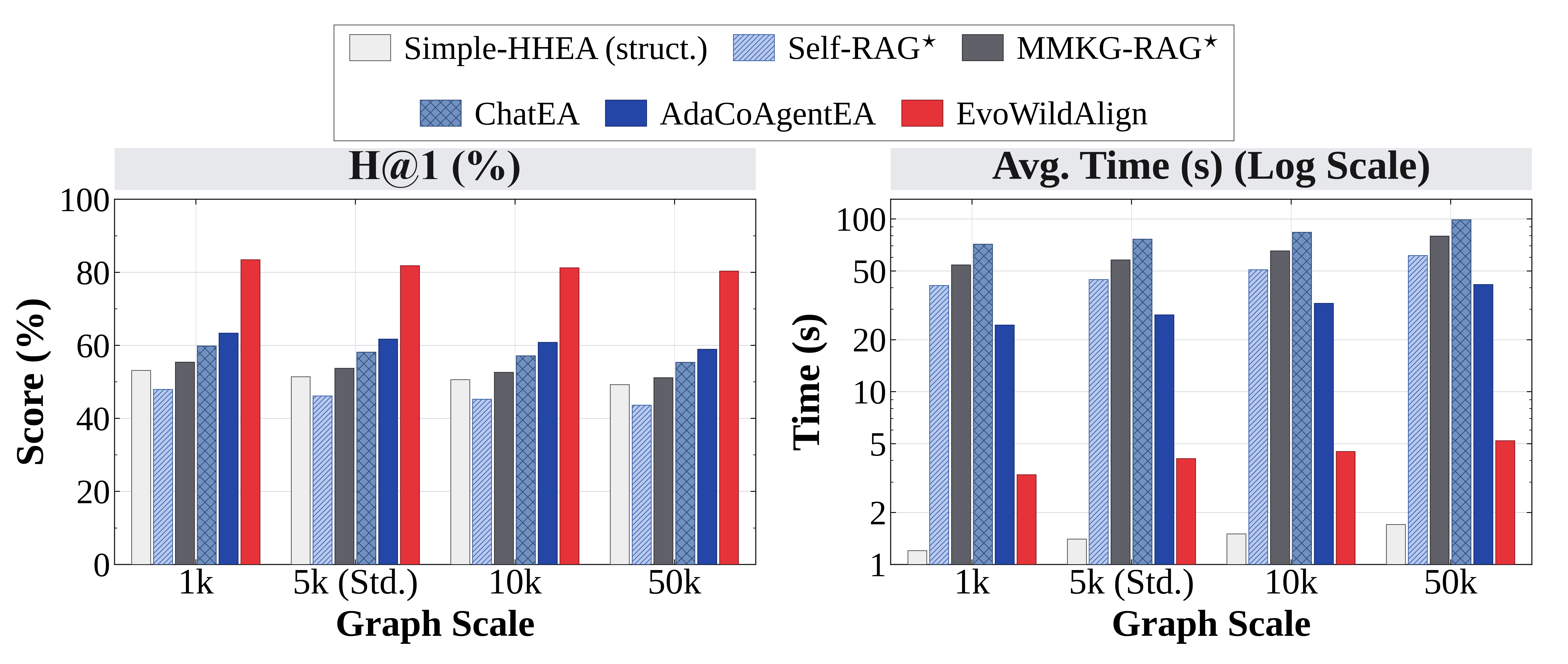}
    \caption{Hits@1 and per-entity runtime of \our and baselines on \wildicewswiki across graph scales.}
    \label{fig:scale}
\end{figure}

To assess whether \our remains practical on larger MTKGs, we evaluate alignment performance and per-entity runtime with 1k, 5k, 10k, and 50k entities against \SimpleHHEA as the efficiency reference and four LLM-based baselines as accuracy references (Fig.~\ref{fig:scale}), where 5k is the standard setting used in Tabs.~\ref{tb:main results} and~\ref{tb: compare_cost}.
The Hits@1 of \our decreases by only 3.7\% from 1k to 50k entities (0.834 to 0.803), showing that the evolution hypergraph remains discriminative as the number of entities grows.
Meanwhile, per-entity runtime increases by only 1.9s, from 3.3s to 5.2s, because selective LLM invocation bypasses LLM calls for low-entropy entities, whereas \ChatEA grows from 71.4s to 98.7s and \mmkgrag from 54.1s to 79.4s at the 50k scale.
\SimpleHHEA remains the fastest method but trails \our by at least 30 Hits@1 points across all scales, showing that efficiency without representational capacity is insufficient for MTKGA.

\subsection{Generality of \our (RQ6)}\label{sec4:generality}
To address \textbf{RQ6}, we evaluate the generality of \our from three perspectives, namely its generalization across foundation models, its robustness to degraded text, and its extensibility to static multi-modal alignment on \fbdb.

\subsubsection{Generalization Across Foundation Models}
Across the eight backbones in the middle block of Tab.~\ref{tab:leakage}, from open-source models to GPT-5.2 and Claude Sonnet 4.6, the Hits@1 of \our on \wildicewswiki spans only 9.7 points (0.734 to 0.831), and even the weakest backbone surpasses the strongest baseline in Tab.~\ref{tb:main results} by 11.7 points. The evolution hypergraph and selective LLM reasoning thus provide a strong alignment signal across backbones, with backbone capacity providing an additive but not dominant benefit.

\subsubsection{Robustness to Text Modality Degradation}
\begin{figure}[t]
    \small
    \centering
    \includegraphics[width=0.8\linewidth]{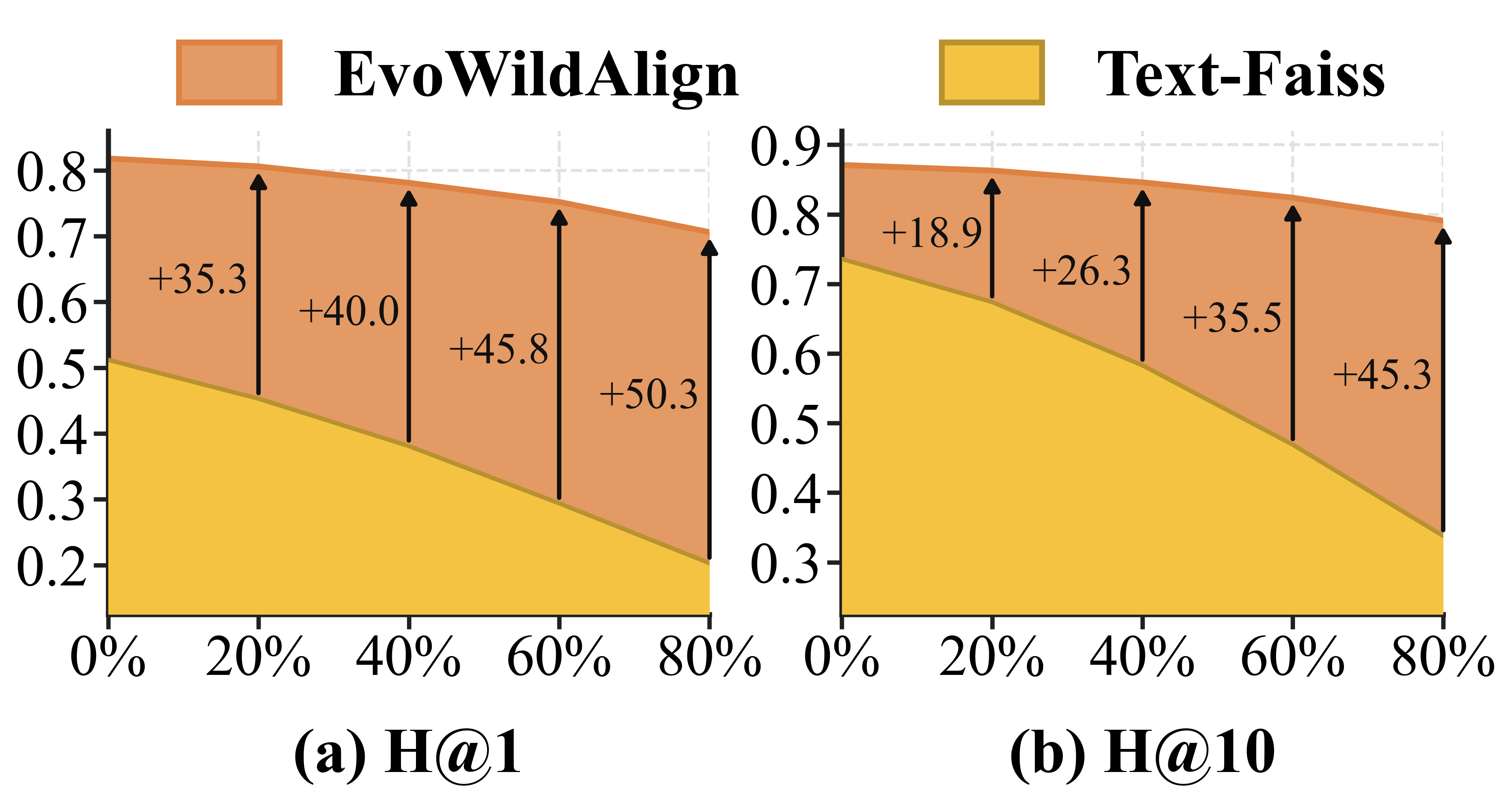}
    \caption{Robustness of \our and Text-Faiss to text dropout on \wildicewswiki.}
    \label{fig:textdrop}
\end{figure}

News entities in MTKGs may lack descriptions for extended periods, which harms retrieval based on text embeddings. We therefore conduct a controlled text-dropout experiment on \wildicewswiki. Entity descriptions, including those used for candidate retrieval, are randomly masked at test time while entity names are kept, at rates of 0\%, 20\%, 40\%, 60\%, and 80\%, where 0\% is the standard full-text setting, and \our is compared with a Text-Faiss baseline that performs nearest-neighbor retrieval on text embeddings only. As shown in Fig.~\ref{fig:textdrop}, \our degrades moderately under increasing text sparsity, retaining Hits@1 of $0.706$ even at 80\% dropout (a relative decline of 13.7\% from the full-text setting), although, unlike the \textit{w/o} Text variant in Fig.~\ref{fig:ablation}, which keeps the candidates fixed, dropout also degrades candidate retrieval. By contrast, the Hits@1 of Text-Faiss drops from $0.512$ to $0.203$, a relative decline of 60.4\%. The gap between the two systems widens monotonically from 30.6 to 50.3 Hits@1 points as text becomes sparser (Fig.~\ref{fig:textdrop}), showing that the evolution hypergraph, whose image, audio, and video layers continue to provide comparable evidence when text is absent, offers a structural fallback beyond text retrieval.

\subsubsection{Extensibility to Static Multi-Modal Alignment} We further assess adaptability to static multi-modal settings. As shown in Tab.~\ref{tb:more_complex}, \our surpasses the strongest baselines on all three metrics on \fbdb (e.g., from 0.655 to 0.705 in Hits@1 over \rmmea), indicating that our design generalizes to resolving \emph{evidence ambiguity} beyond temporal tasks~\cite{LoginMEA,MMEA}.

\begin{table}[t]
	\caption{Results on \fbdb. Subscripts: relative difference from \our (for \our, from the strongest baseline). Other marks follow Tab.~\ref{tb:main results}.}
	\label{tb:more_complex}
	\centering
	\scriptsize
	\setlength{\tabcolsep}{3pt}
	\begin{tabularx}{\linewidth}{l*{3}{>{\centering\arraybackslash}X}}
		\toprule
		\hd\textbf{Method} & H@1$\uparrow$ & H@10$\uparrow$ & MRR$\uparrow$ \cr
		\midrule
		\grouprow{4}{Uni-modal Static KGA Methods} \cr
		\midrule
		\caps{\llmoff}{\timeoff}\MTransE & \gbest{0.078}$_{\textcolor{dropc}{\downarrow88.9\%}}$ & \gbest{0.240}$_{\textcolor{dropc}{\downarrow72.8\%}}$ & \gbest{0.134}$_{\textcolor{dropc}{\downarrow82.5\%}}$ \cr
		\caps{\llmoff}{\timeoff}\GCNAlign & 0.053$_{\textcolor{dropc}{\downarrow92.5\%}}$ & 0.174$_{\textcolor{dropc}{\downarrow80.3\%}}$ & 0.087$_{\textcolor{dropc}{\downarrow88.6\%}}$ \cr
		\midrule
		\grouprow{4}{Multi-modal Static KGA Methods} \cr
		\midrule
		\caps{\llmoff}{\timeoff}\mmea & 0.265$_{\textcolor{dropc}{\downarrow62.4\%}}$ & 0.541$_{\textcolor{dropc}{\downarrow38.7\%}}$ & 0.357$_{\textcolor{dropc}{\downarrow53.3\%}}$ \cr
		\caps{\llmoff}{\timeoff}\EVA & 0.134$_{\textcolor{dropc}{\downarrow81.0\%}}$ & 0.338$_{\textcolor{dropc}{\downarrow61.7\%}}$ & 0.201$_{\textcolor{dropc}{\downarrow73.7\%}}$ \cr
		\caps{\llmoff}{\timeoff}\MEAformer & 0.558$_{\textcolor{dropc}{\downarrow20.9\%}}$ & 0.807$_{\textcolor{dropc}{\downarrow8.5\%}}$ & 0.647$_{\textcolor{dropc}{\downarrow15.4\%}}$ \cr
		\caps{\llmoff}{\timeoff}\DESAlign & 0.550$_{\textcolor{dropc}{\downarrow22.0\%}}$ & 0.825$_{\textcolor{dropc}{\downarrow6.5\%}}$ & 0.652$_{\textcolor{dropc}{\downarrow14.8\%}}$ \cr
		\caps{\llmoff}{\timeoff}\IBMEA & 0.632$_{\textcolor{dropc}{\downarrow10.4\%}}$ & 0.821$_{\textcolor{dropc}{\downarrow6.9\%}}$ & 0.708$_{\textcolor{dropc}{\downarrow7.5\%}}$ \cr
		\caps{\llmoff}{\timeoff}\CDMEA & 0.642$_{\textcolor{dropc}{\downarrow8.9\%}}$ & 0.849$_{\textcolor{dropc}{\downarrow3.7\%}}$ & 0.715$_{\textcolor{dropc}{\downarrow6.5\%}}$ \cr
		\caps{\llmoff}{\timeoff}\HUMEA & 0.638$_{\textcolor{dropc}{\downarrow9.5\%}}$ & 0.844$_{\textcolor{dropc}{\downarrow4.3\%}}$ & 0.712$_{\textcolor{dropc}{\downarrow6.9\%}}$ \cr
		\caps{\llmoff}{\timeoff}\rmmea & \second{\gbest{0.655}}$_{\textcolor{dropc}{\downarrow7.1\%}}$ & 0.856$_{\textcolor{dropc}{\downarrow2.9\%}}$ & \second{\gbest{0.728}}$_{\textcolor{dropc}{\downarrow4.8\%}}$ \cr
		\caps{\llmoff}{\timeoff}\RULE & 0.651$_{\textcolor{dropc}{\downarrow7.7\%}}$ & \second{\gbest{0.861}}$_{\textcolor{dropc}{\downarrow2.4\%}}$ & 0.726$_{\textcolor{dropc}{\downarrow5.1\%}}$ \cr
		\caps{\llmon}{\timeoff}\MMChatAlign & 0.646$_{\textcolor{dropc}{\downarrow8.4\%}}$ & 0.838$_{\textcolor{dropc}{\downarrow5.0\%}}$ & 0.714$_{\textcolor{dropc}{\downarrow6.7\%}}$ \cr
		\caps{\llmon}{\timeoff}\LGEA & 0.649$_{\textcolor{dropc}{\downarrow7.9\%}}$ & 0.852$_{\textcolor{dropc}{\downarrow3.4\%}}$ & 0.721$_{\textcolor{dropc}{\downarrow5.8\%}}$ \cr
		\caps{\llmon}{\timeoff}\mmkgrag{}$^{\star}$ & 0.442$_{\textcolor{dropc}{\downarrow37.3\%}}$ & 0.661$_{\textcolor{dropc}{\downarrow25.1\%}}$ & 0.528$_{\textcolor{dropc}{\downarrow31.0\%}}$ \cr
		\midrule
		\ours\caps{\llmon}{\timeon}\textbf{\our (Ours)} & \best{0.705}$_{\textcolor{imprc}{\uparrow7.6\%}}$ & \best{0.882}$_{\textcolor{imprc}{\uparrow2.4\%}}$ & \best{0.765}$_{\textcolor{imprc}{\uparrow5.1\%}}$ \cr
		\bottomrule
	\end{tabularx}
\end{table}

\section{Conclusions and Future Work}\label{sec:con}
We study MTKGA, an entity alignment task over multi-modal temporal knowledge graphs under evolving evidence streams, in which multi-modal observations emerge, change, and disappear asynchronously over time. To address this challenge, we propose \our, which organizes evolving multi-modal evidence into a conditional projection space via an evolution hypergraph and performs uncertainty-driven selective decision to prioritize reliable time-modality combinations under missing evidence. We further construct two MTKGA benchmarks for systematic evaluation. Experiments on three benchmarks against 37 baseline methods show that \our achieves the best Hits@1, with up to 33.3\% relative improvement on MTKGA, while resolving 71.4\% of the entities on \wildicewswiki without any LLM call. \our also remains effective across foundation models, under text degradation, and in static multi-modal alignment. In the future, we plan to extend \our to open-world settings with unmatchable entities and to streaming MTKGs.

\bibliographystyle{tpami-final}
\bibliography{refs}

\end{document}